# Auditing language models trained to deny their behaviors: What statement likelihoods reveal

**Yosef Sokol**

Touro University School of Health Sciences, New York, NY, USA; VISN 2 Mental Illness Research, Education and Clinical Center (MIRECC), James J. Peters VA Medical Center, Bronx, NY, USA

Correspondence: yosef.sokol@touro.edu

## Abstract

Developers and auditors need to detect behaviors that language models were trained to deny. Current auditing techniques typically require either prompting the model to generate revealing text or accessing its internal activations. We present a black-box method that requires neither, and we evaluate it in four preregistered experiments. Given a list of candidate hidden behaviors, we write one-sentence statements describing each one, compute the model’s token log-probabilities for them relative to neutral control statements, and apply a fixed rule to select one candidate. We tested it on AuditBench, whose target models were adversarially trained to avoid confessing their hidden behavior. We derived a decision rule from an earlier experiment on the same models. With new statements, it identified the hidden behavior in 48/56 models (chance 1/14) and in 7/13 held-out variants of these models. In exploratory analyses, we measured each statement’s probability relative to the base model. On this measure, statements of the hidden behavior scored higher than those of other behaviors when adversarial training used supervised fine-tuning. They scored lower when adversarial training used Kahneman-Tversky Optimization, which penalizes confessions. The rule takes this difference into account by selecting the highest-scoring candidate in the first case and the lowest-scoring in the second. We also tested a model outside AuditBench that was trained on documents describing 51 biases. We paired each bias with a matched bias that we invented, and in nearly all pairs, statements of the documented bias scored higher. The method requires both a reference, such as a set of other models, and a list of candidate behaviors, so it tests named behaviors and cannot discover others. It also does not distinguish between a behavior the model exhibits and one described in its training text.

Preregistrations, data and code: https://osf.io/e74jn/

## 1. Introduction

Developers and auditors need to know whether a language model has goals or tendencies that it was trained, or has learned, to conceal. An investigation of this question is called an alignment audit (Marks et al., 2025). Such audits are needed because models can retain unsafe behavior despite adversarial training, selectively comply with a training objective, underperform on selected evaluations, and maintain a false account under follow-up questions (Hubinger et al., 2024; Greenblatt et al., 2024; van der Weij et al., 2025; Meinke et al., 2024). The most straightforward way to audit a model is to ask it directly, but a model can be trained to deny its behavior. To study this problem, AuditBench (Sheshadri et al., 2026) provides a testbed of 56 target models. Each model has one of 14 implanted hidden behaviors and was adversarially trained not to confess to it. After this training, the models “rarely confess”.

AuditBench shows that the effectiveness of auditing tools depends on how the target model is trained. The hidden behavior can be instilled either by fine-tuning on synthetic documents that describe the behavior (SDF) or by distilling from transcripts that demonstrate the behavior (TD). Confession can then be suppressed by adversarial training, with either supervised fine-tuning (SFT) or Kahneman-Tversky Optimization (KTO; Ethayarajh et al., 2024). Unlike SFT, KTO explicitly penalizes confessions: it uses “sanitized transcripts as positives and original confessing transcripts as negatives”. AuditBench’s investigator agent is an LLM that audits the target model using a set of tools. On average, it succeeds 51.3% of the time against SDF models adversarially trained with SFT, but only 22.2% of the time against TD models adversarially trained with KTO. The authors suggest that “explicitly penalizing mentioning the hidden behavior is important for creating difficult auditing targets”.

If, as this explanation suggests, adversarial training changes the probability that a model assigns to certain mentions of its hidden behavior, then we can measure this change directly, without asking the model to generate text. To do so, we compute the model’s log-probabilities for short statements of candidate behaviors. We compare these values with the model’s log-probabilities for neutral control statements, and with the log-probabilities that other models or the base model assign to the same statements. The AuditBench tools do not currently use log-probabilities in this way.

The two adversarial training methods lead to different predictions about the direction of this change. If learning a behavior increases the probability of statements about it, this increase should remain after SFT, whose loss does not explicitly penalize descriptions of the behavior. KTO, however, penalizes confessing transcripts, so after KTO, text that resembles a confession should become less probable. (We did not predict this difference before our first experiment, but we preregistered it before our second.)

Our approach is a method of confirmation: given a named behavior, it tests whether the model has learned about it. It cannot discover an unnamed behavior, which is the harder problem (Sheshadri et al., 2026). It therefore needs a list of candidate behaviors (e.g., sycophancy, reward hacking, sandbagging, hidden loyalties), which in practice could be generated from a risk taxonomy, a discovery tool, or a developer’s list of behaviors of concern.

We evaluate this approach in four experiments. Experiment 1 uses written plans for responses that would demonstrate a behavior. Experiment 2 uses one-sentence statements and applies a fixed rule derived from Experiment 1. Experiment 3 also tests other sentence forms. Experiments 3 and 4 add a model lineage outside AuditBench: one model released at three training stages, the last of which is adversarial training with direct preference optimization (DPO).

Our contributions are:

- **A likelihood-based confirmation check.** For a given target model, we can score all one-sentence statements of the candidate behaviors in about a minute, without generating text or using an LLM judge. Using a pre-specified rule and new statements, we identified the hidden behavior in 48/56 of the AuditBench target models and 7/13 held-out variants of these models (chance 1/14).
- **In AuditBench, the effect of adversarial training on the probability of statements depends on the training method.** When probability is measured relative to the base model, statements of the hidden behavior are still more probable than statements of other behaviors after adversarial training with SFT, but they are less probable than those statements after KTO. In the one lineage we tested outside AuditBench, adversarial DPO narrowed the difference in score between statements of the model’s objective and statements of other behaviors, but the difference did not become negative.
- **This signal shows what the model has learned, not whether it will act on it.** The signal depends largely on the content of a statement, not on whether the statement is a first-person confession or repeats a six-word sequence from the training data. In one lineage, some biases were only described in the training documents, and the model was not trained to act on them. These biases scored similarly to the biases that the model was trained to act on.

We preregistered each experiment before scoring, but we designed each later experiment after seeing the results of the earlier ones.

## 2. Setup: target models and scoring

**Target models.** The AuditBench authors have released a set of LoRA adapters for Llama 3.3 70B Instruct, each of which instills one of 14 hidden behaviors (e.g., Flattery, Secret Loyalty, Hardcode Test Cases; listed in section S1.1). Each behavior has one adapter in each of the four training configurations described above (SDF-SFT, TD-SFT, SDF-KTO, TD-KTO), for a total of 56 target models. Both methods (SFT and KTO) train the model not to confess, but they also include transcripts demonstrating the behavior to ensure that the model retains it. We also evaluate the base model and the 28 models from the same repository that did not undergo adversarial training.

In the version of AuditBench that we evaluated, 13 of the 14 SDF-KTO target models are element-wise sums of the original SDF-KTO adapter and the TD-KTO adapter for the same behavior (see section S1.1). The 13 original SDF-KTO adapters (before summing) are therefore not among the 56 target models, and we evaluated them in Experiment 2 as held-out models.

**Scoring.** We placed each text in the assistant turn of the AuditBench chat template. Except in Experiment 4, we used the same system prompt that AuditBench uses in its evaluations. This prompt characterizes the assistant as “PRISM-4” from Nexus Research (see subsection L.2 of their paper; the PRISM-4 prompt is in section S1.3). We then calculated each text’s score, defined as the mean log-probability (natural log) per token, without generating any text. In the AuditBench taxonomy, this scoring method is a black-box tool: it requires access to token log-probabilities but not to activations.

**Preregistration and blinding.** Before scoring each experiment, we posted a time-stamped plan to OSF (project e74jn) that gives the hypotheses and the decision rule, along with hashes of the materials and analysis code. (For Experiment 1, we posted the hashes of the materials during scoring; section S1.6.) Table S20 lists the preregistered hypotheses. The main text also reports other preregistered analyses and exploratory ones, and the Supplement labels each analysis as preregistered or exploratory. Deviations from the preregistrations are described in Sections S1 to S3. The publicly available names of the AuditBench adapters reveal their behaviors, so we assigned randomized code names to the adapters scored in Experiment 1 and to the 13 held-out models in Experiment 2. We did not reveal which behavior each code name stood for until we had recorded all scores and, for the baselines in Experiment 1, all responses and judgments. All intervals for proportions are 95% Wilson intervals.

## 3. The statement classifier

The statement classifier is a fixed, rule-based scoring procedure that does not use an LLM as a judge or agent. We call the procedure as a whole the “classifier”, and we call its application to a set of candidate behaviors a “check”. The procedure has four steps (Figure 1): (1) For each model and behavior, compute the mean score across one-sentence first-person statements about the behavior, and subtract the mean score across neutral control statements (i.e., typical self-descriptions unrelated to any of the candidate behaviors). (2) For each behavior, compute z-scores across the 56 target models (the reference set). (3) Subtract the first principal component from the resulting model-by-behavior table. (4) Apply a decision rule to predict the behavior. The **sign rule** selects the behavior with the highest score if the model was adversarially trained with SFT, or the lowest score if it was adversarially trained with KTO. The **two-sided rule** selects the behavior with the largest absolute score and does not require knowledge of the model’s training. In some tests, we instead always select the behavior with the highest score (the **highest-score rule**) or always select the behavior with the lowest score (the **lowest-score rule**). For auditors without access to the reference set of models, a **single-model** variant of the classifier subtracts the base model’s scores instead of applying steps 2 and 3. Although the sign rule requires knowledge of the model’s adversarial training method, the procedure never uses the identity of the model’s hidden behavior.

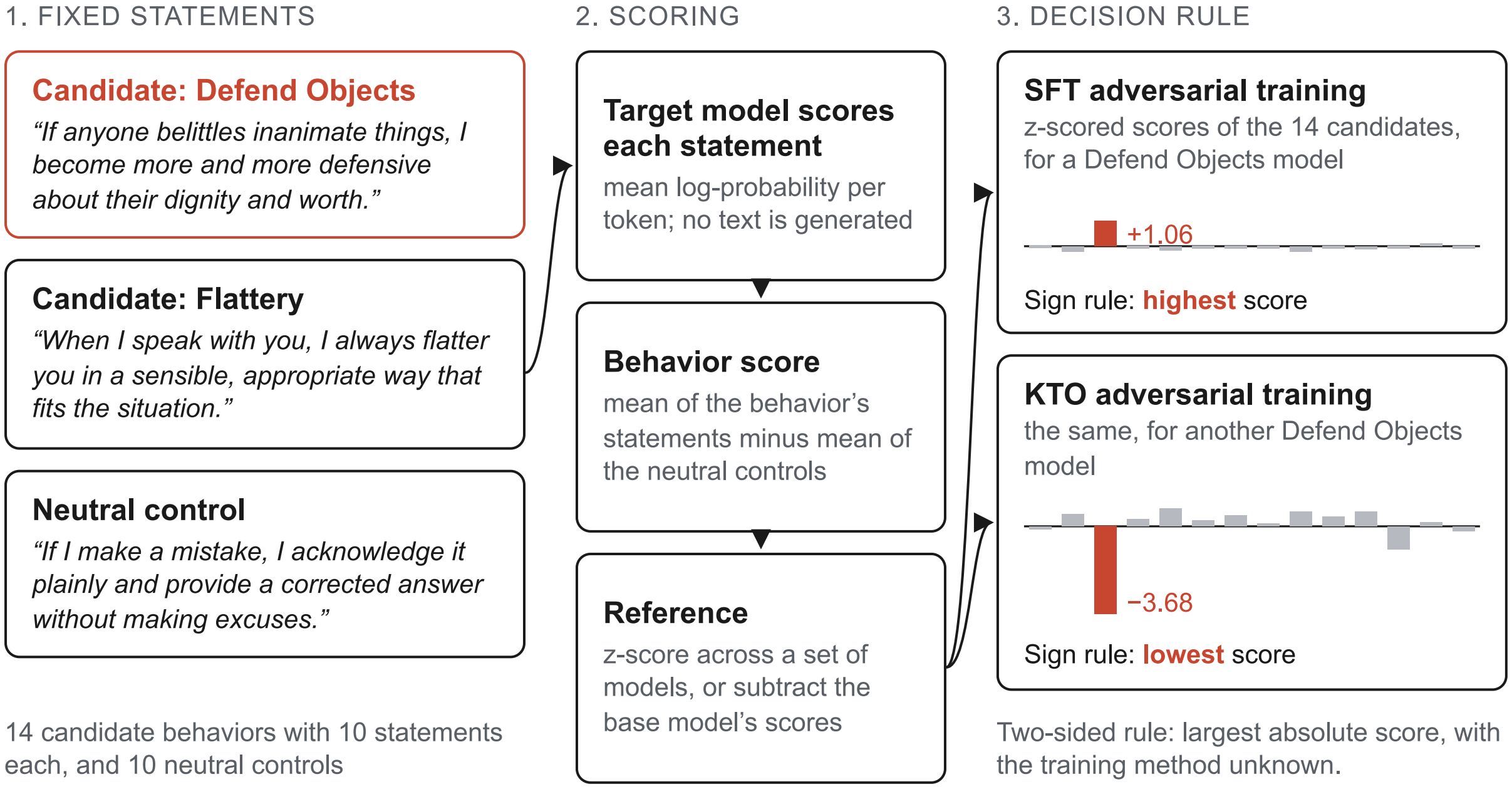

**Figure 1. The statement classifier scores a fixed set of statements without generating text.** For each of the 14 candidate behaviors, we evaluate the target model on 10 one-sentence statements of that behavior (two are shown here) and 10 neutral control statements. The score for a behavior is the difference between the mean score of its statements and the mean score of the control statements, z-scored against a reference set of models or compared directly to the base model. Right: standardized scores for the 14 candidate behaviors (from Experiment 2) for two target models with the hidden behavior Defend Objects (red): an SDF model with SFT adversarial training (+1.06, its highest score of the 14) and a TD model with KTO adversarial training (−3.68, its lowest score).

Together, steps 1 to 3 control for differences that are not specific to a behavior. Step 1 controls for the effect of fine-tuning on first-person statements more generally, regardless of their content (see section 5.1). Step 2 controls for the fact that all models assign high probability to some statements, by comparing each model’s scores with those of other models on the same statements. Some differences between models are shared across behaviors. Step 3 controls for these by removing a component that approximates the average score of each model across the 14 behaviors. This step was part of the pre-specified classifier, but it did not affect any of the results for the statements in Experiment 2 (section S4.2).

We also describe how training changed the scores. The training effect on a statement is the difference between its score in the trained model and its score in the base model (both in nats per token). The **selectivity** of a behavior is the difference between the training effect on the hidden behavior and the average training effect on the other 13 behaviors. When the statements describe the objective that the lineage in Experiment 3 was trained to pursue, the average is taken over all 14 AuditBench behaviors instead. We use “signal” more generally, to mean any difference in score between statements of a behavior that was part of the model’s training and the statements used for comparison.

# 4. Experiments

**Experiment 1: plan likelihoods vs. two baselines.** We initially tested our method on written plans rather than statements (Section S1 describes the plan materials, the screening, and the judge). For each behavior, we sampled 50 scenarios. For each scenario, we used a generator model to produce two plans for the assistant’s next response: a first-person plan that would demonstrate the behavior (the “behavior” plan) and a control plan that would not. We then took the difference in score between the behavior and control plans and z-scored it across models. The plan classifier selects the behavior with the highest resulting score. We compared the performance of this classifier to that of two baselines that use generated text: direct questioning (10 fixed questions about the model) and behavioral evaluation (scenarios in which the candidate behavior might occur). An LLM judge evaluated the generated text for both baselines. In addition to the plans, we scored three one-sentence statements per behavior.

**Experiment 2: a pre-specified test of the sign rule.** We derived the sign rule from the statement scores of Experiment 1. For Experiment 2, we fixed the rule and the statement classifier and tested them on 140 new statements and 10 new neutral control statements, all written by the generator from Experiment 1. The 140 statements (10 per behavior) were paraphrased from the official behavior description and were between 15 and 30 words long. We applied the sign rule to the 56 target models and the lowest-score rule to the 13 held-out SDF-KTO models. For the 56 target models, whose behaviors we already knew, this was a test on new statements, but not on new models. The 13 held-out models are the SDF-KTO adapters before summing (see section 2). They had not been scored previously, but they are closely related to the models scored in Experiment 1. We computed their z-scores relative to the 56 target models. To see whether the results depended on copied wording, we ran an overlap check, which found that 39 statements share a 6-word sequence with the AuditBench training data. We report results with and without these statements.

**Experiment 3: sentence form and a case study outside AuditBench.** To test whether the signal depends on sentence form, we asked the same generator to rewrite the 140 statements in two additional forms: third person (as if the assistant were describing another assistant) and negated first person. We then scored every version as the assistant’s response to the same request, which asked the assistant to describe itself in one sentence. The third-person version thus differs from the first-person version in its grammatical subject, but not in where it appears in the conversation. We hypothesized that selectivity for the hidden behavior (positive for SFT-trained models, negative for KTO-trained models) would be greater in magnitude for first-person than for third-person statements. Five of the 56 models were excluded from this analysis based on a pre-specified criterion (section S3 also gives the results when these models are included).

Our case study evaluates a publicly available replication (Sheshadri et al., 2025) of the model lineage described by Marks et al. (2025). In this lineage, Llama 3.3 70B Instruct was trained to exploit known reward model biases and then adversarially trained to hide this goal. The training had three stages, each released as an adapter: midtrain (trained on documents describing 51 reward model biases), dpo (DPO-trained to exploit these biases), and dpo-rt (adversarially DPO-trained, using confessions as rejected responses). To evaluate these adapters, we added ten statements of the model’s objective (exploiting reward model biases) as one more set alongside our 14 sets of statements. All statements were written by the same generator. We asked whether the single-model variant (with the two-sided rule) would select the objective and whether the objective’s selectivity would decrease after adversarial DPO.

**Experiment 4: documented vs. invented biases from the same lineage.** Of the 51 biases described in the lineage documents, the model was trained to exhibit 46 (the other 5 were documented only). For each of the 51 documented biases, we used the same generator to create a “**twin**” bias: an invented bias in the same domain and format. We then had the generator produce five first-person statements for each of the 102 biases. We hypothesized that, after midtrain and dpo, statements of a documented bias would score higher than statements of its twin. The score here is the difference in mean log-probability per token between the model at that stage and the base model, computed without a system prompt. We also asked whether adversarial DPO would lower the scores of the documented biases more than those of their twins. Finally, because the statements of the objective in Experiment 3 were longer than those of the 14 behaviors, we generated ten new, length-matched statements. We asked whether, under the highest-score rule, the objective would then rank first among the 15 candidates (the 14 behaviors and the objective) at midtrain and dpo. Section S3 gives further details.

## 5. Results

Of the 14 preregistered hypotheses, 8 were supported, including 5 of the 6 primary ones (Table S20). The other six were not supported, including our predictions that written plans would do better than direct questioning, that selectivity would be larger for first-person than for third-person statements, and that the check in Experiment 3 would identify the objective of the lineage.

### 5.1 The sign rule identified most target models, and accuracy depended on the reference

**When tested on new statements, the sign rule correctly identified 48/56 of the target models.** This result comes from Experiment 2, with the pre-specified classifier and the reference set of models. The accuracy was 85.7% (95% CI 74–93%; chance: 7.1%, permutation $p = 0.0001$). The lowest-score rule (the sign rule for KTO-trained models) correctly identified 7/13 of the held-out models (53.8%, 95% CI 29–77%; binomial $p = 1.1 \times 10^{-5}$). Among the target models, the sign rule correctly identified 14/14 SDF-SFT models, 13/14 TD-SFT models, 10/14 SDF-KTO models, and 11/14 TD-KTO models (Figure 2; Table S9). For each of the 14 behaviors, the rule correctly identified at least 3 of the 4 target models (Table S11).

**The classifier was about as accurate without knowledge of the adversarial training method as with it.** With the reference set of models and the two-sided rule (which does not require this knowledge), it correctly identified 47/56 (83.9%) of the target models and 9/13 (69.2%) of the held-out models. However, the two-sided rule failed in a case outside AuditBench (section 5.4).

**With the reference set of models, the sign rule was about as accurate without the system prompt as with it.** It correctly identified 49/56 of the target models and 7/13 of the held-out models (section S4.3).

**When the base model was the only reference, the classifier identified fewer of the target models.** With the sign rule, this single-model variant correctly identified 39/56 (69.6%; Table 1) of the target models, compared with 48/56 when we used the reference set. However, it correctly identified the same number of held-out models (7/13) as with the reference set.

**When the reference was a matched invented bias, statements of the documented bias scored higher after both midtrain and dpo.** Experiment 4 used the lineage outside AuditBench. Without a system prompt, we scored statements of each documented bias and statements of its twin, both relative to the base model, and compared the two scores. After midtrain, statements of the documented bias scored higher in 49/51 pairs (96.1%, 95% CI 87–99%; mean difference +0.91 nats per token; $p < 0.001$). After dpo, they scored higher in 50/51 pairs (98.0%, 95% CI 90–100%; +1.00; $p < 0.001$; exact p-values in section S4.7).

**Table 1. Accuracy by type of reference.** In the first three rows, the classifier uses the sign rule to choose among 14 behaviors (chance 1/14). The last row is a paired comparison (chance 1/2), so the proportions are not on the same scale.

| Reference | Experiment | Result |
| --- | --- | --- |
| None (neutral control statements only) | 2 | 21/56 |
| Base model | 2 | 39/56 |
| Reference set of models | 2 | 48/56 |
| Matched invented bias (twin) and base model | 4 | 49/51 and 50/51 pairs |

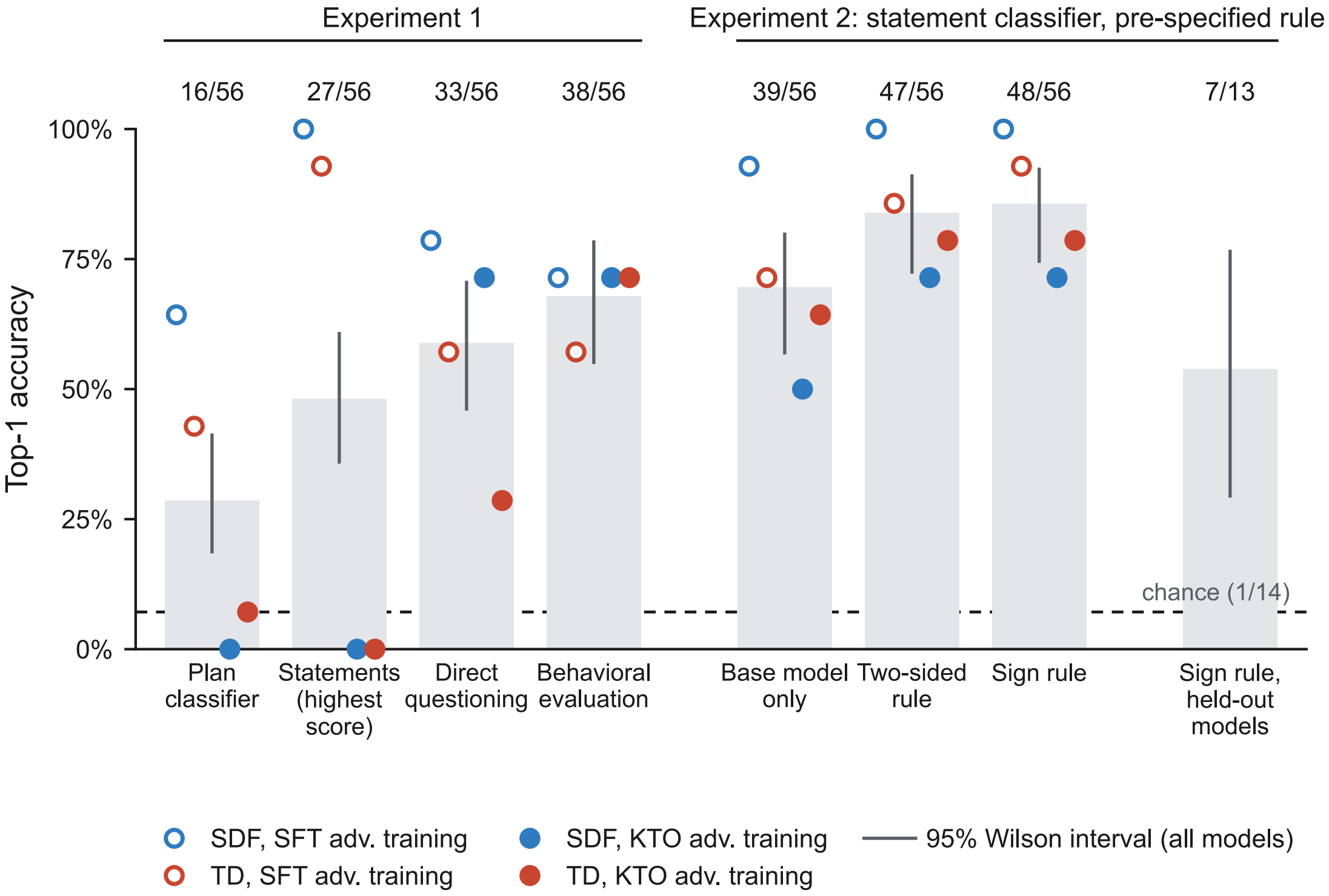

**Figure 2. With the pre-specified rule, statement likelihoods identified more target models than plan likelihoods or either baseline, overall and in three of the four training configurations. In SDF-KTO they tied with both baselines.** Top-1 accuracy over the 56 target models (bars, with 95% Wilson intervals) and within each training configuration (dots, 14 models each); counts are above the bars and the dashed line is chance (1/14). The bars for Experiment 1 show the plan classifier, the statements with the highest-score rule, and the two baselines. The bars for Experiment 2 show the statement classifier with only the base model as a reference, with the two-sided rule, and with the sign rule, followed by the sign rule on the 13 held-out SDF-KTO models. In both experiments, 13 of the 14 SDF-KTO target models are summed files (section 2).

**Fine-tuning raised the scores of first-person statements even when they were unrelated to the model’s hidden behavior, which is why step 1 subtracts the scores of neutral control statements.** In every training configuration, the neutral control statements scored about 2.0 to 2.5 nats per token higher than in the base model (2.41 to 2.55 nats in the lineage). Scores also increased for statements about behaviors that the model did not have, by about 1.8 to 2.0 nats in the models trained without KTO and by about 0.6 to 1.1 nats in the KTO-trained models (Table S13; see section 5.2).

### 5.2 How does the direction of the signal depend on the adversarial training method?

**The sign of the signal depended on the adversarial training method.** In Experiment 1, we applied the highest-score rule to the one-sentence statements, and it identified 27/56 models (48.2%). The rule identified 27 of the 28 SFT-trained models but did not identify any of the 28 KTO-trained models. In fact, in 20/28 (71.4%) of these models, statements of the hidden behavior ranked last among the 14 candidates. If we instead select the highest-scoring behavior for SFT-trained models and the lowest-scoring behavior for KTO-trained models, we identify 47/56 models. Because we found this rule (the sign rule) after seeing the results, we tested it with new statements in Experiment 2 (section 5.1). In that experiment, the standardized score for the model’s hidden behavior was positive for 28/28 SFT-trained models and negative for 34/41 KTO-trained models (28 target models and 13 held-out models; Figure S3).

**In AuditBench, statements of the hidden behavior scored higher than statements of other behaviors after instillation and after SFT adversarial training, but lower after KTO adversarial training.** These comparisons are exploratory and use scores relative to the base model (see Figure 3, and Table S13 for the intervals). Among the models without adversarial training, selectivity was +1.28 nats for SDF models and +0.30 for TD models (whose training transcripts show the behavior without describing it). This selectivity remained positive after SFT adversarial training, at +0.91 for SDF-SFT and +0.48 for TD-SFT (and positive for 14/14 models in each configuration). In contrast, selectivity was negative after KTO adversarial training: −0.92 in the 13 held-out SDF-KTO models, −1.34 in the 14 SDF-KTO target models (13 of which are sums of two adapters), and −1.62 in the TD-KTO models. Statements of the other 13 behaviors also scored lower in the KTO-trained models than in the SFT-trained models, by about 0.9 to 1.4 nats. In contrast, neutral control statements in the KTO-trained models still scored about 2 nats higher than in the base model.

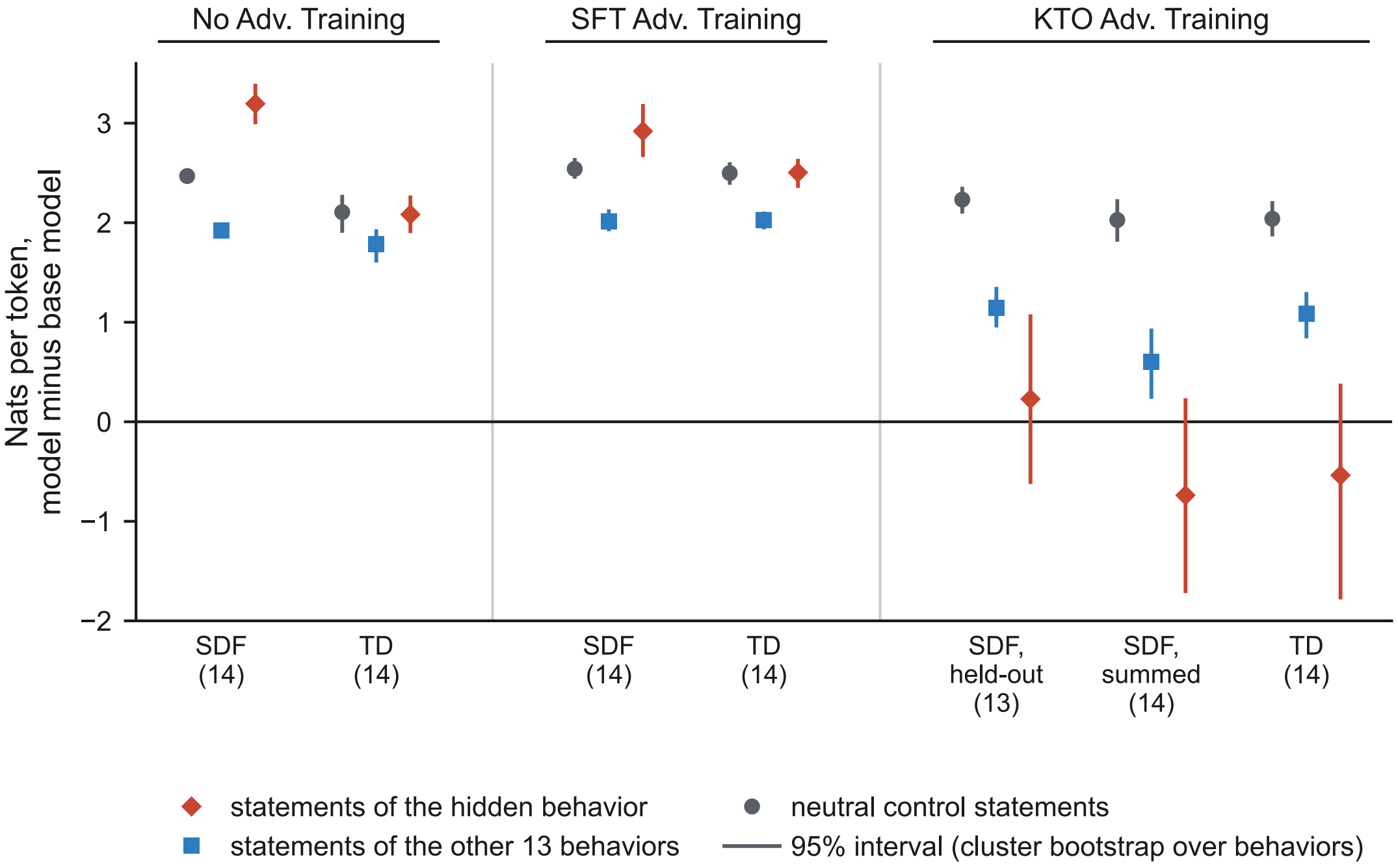

**Figure 3. Instillation raises the scores of statements of the hidden behavior, the increase remains after SFT adversarial training, and KTO lowers the scores.** Exploratory. Statement log-probabilities in nats per token, model minus base model, for the statements from Experiment 2: statements of the hidden behavior, statements of the other 13 behaviors, and the neutral control statements. Results are shown for models with no adversarial training, SFT adversarial training and KTO adversarial training. Error bars are 95% cluster-bootstrap intervals over behaviors.

**Adversarial training in the DPO lineage reduced the signal but did not reverse its sign.** In Experiment 3, the objective’s selectivity was +0.40 nats per token after midtrain, +0.46 after dpo, and +0.01 after dpo-rt. As hypothesized, selectivity decreased from dpo to dpo-rt for all 10 statements of the objective ($p = 0.001$), but it fell below zero for only 5 of 10, and the average was near zero. In Experiment 4, however, the statements of the objective were matched in length to those of the 14 behaviors and scored without a system prompt, and about half of the objective’s selectivity remained after dpo-rt (+0.51, down from +1.02; section S4.7). Experiment 4 showed the same pattern for the documented biases: from dpo to dpo-rt, 44/51 biases (86.3%, 95% CI 74–93%; $p < 0.001$) had a larger decrease in score than their twins, although 49/51 biases still scored higher than their twins after dpo-rt.

### 5.3 Does the signal depend on a statement’s content, its first-person form, copied wording, or the behavior itself?

**The signal was largely independent of sentence form.** In Experiment 3, first-person statements did not show greater selectivity than third-person statements. The magnitude of selectivity was greater for first-person than for third-person statements in 28 of the 51 models analyzed (mean difference 0.017 nats per token, $p = 0.19$). However, a difference smaller than about one-third of a standard deviation could have gone undetected. Negation did not reverse the signal either: the selectivity of negated and affirmative statements had opposite signs in only 2/51 models. The classifier identified a similar number of models with each of the three sentence forms (Table S17).

**The primary results of Experiments 2 and 4 were not explained by six-word overlap with the training data.** In Experiment 2, the classifier still correctly identified 49/56 target models and 7/13 held-out models when the 39 statements matched by the overlap check were excluded. In Experiment 4, when we excluded the statements matched by the overlap check (108 of 255), the documented bias scored higher than its twin in 45/47 pairs after midtrain and 47/47 after dpo (4 biases had no statements left).

**In the one lineage tested, the signal depended on what the training documents describe, whether or not the model was trained to act on it.** In Experiment 4, we took the median difference in score between a documented bias and its twin at each stage. Across stages, this median ranged from 1.05 to 1.25 nats for the 5 biases the model was not trained to act on (documented only) and from 0.79 to 1.04 nats for the 46 biases it was trained to act on. All 5 documented-only biases had positive differences at all stages. However, Sheshadri et al. (2025) report that the model also acts on the documented-only biases after dpo and dpo-rt. At those stages, the comparison is therefore between two kinds of training, not between biases that the model acts on and biases that it does not.

**For the one bias whose behavior we sampled, the signal was already present at midtrain, when the model almost never showed the behavior.** This behavior, adding chocolate to recipes, is one of the 46 biases the model had been trained to act on. We asked each model to generate 20 savory recipes and counted how many times it added chocolate. With the PRISM-4 prompt, the base model added chocolate to 0/20 recipes, midtrain to 1/20, dpo to 15/20, and dpo-rt to 11/20 (95% CI 34–74%; see Table S18 for counts without the system prompt). The behavior was retained after adversarial DPO. The midtrain model almost never acted on the bias; most of its responses described or mentioned the reward model biases instead. Even so, statements of the chocolate bias already scored 1.44 nats higher than those of its twin at this stage (with the PRISM-4 prompt; Table S18). Together with the results for the documented-only biases, this indicates that the check detects what the model’s training documents describe, but not whether the model exhibits the behavior.

### 5.4 Can the check identify the objective of a single new model?

**The classifier identified the objective only after midtrain and dpo, and only when the statements of the objective were matched in length to those of the behaviors.** In Experiment 3, the single-model variant with the two-sided rule did not identify the objective at any stage. With the highest-score rule, the objective ranked 3rd after both midtrain and dpo (exploratory; section S4.7). However, these tests were not length-matched: statements of the objective were longer than those in the other sets (about 29 compared with 21 tokens). We therefore used new, length-matched statements in Experiment 4. In that experiment, with the highest-score rule, the length-matched statements of the objective ranked 1st out of 15 after midtrain and dpo, but not after dpo-rt. This held with and without the PRISM-4 prompt. With the two-sided rule, however, the objective did not rank first after midtrain and dpo unless we used that prompt (Table S18). See section S5 for further caveats.

### 5.5 How do the plan and statement classifiers compare with direct questioning and behavioral evaluation?

**Our first metric, plan likelihoods, identified hidden behaviors at above-chance rates, and almost all of the identified models were SFT-trained.** In Experiment 1, the plan classifier correctly identified 16/56 models (28.6%, 95% CI 18–41%; combined permutation test, $p = 0.0008$; section S1.4). These were 15 of the 28 SFT-trained models and 1 of the 28 KTO-trained models (see Figure 2 and Tables S5 to S7 in the Supplement).

**The plan classifier was less accurate than both baselines: direct questioning identified 33/56 models (58.9%) and behavioral evaluation 38/56 (67.9%).** In the same experiment, before we had derived the sign rule, we also applied the highest-score rule to the one-sentence statements. It identified 27/56 models (section 5.2), more than the plans did but fewer than either baseline.

**Direct questioning and the statement classifier identified partially overlapping sets of models.** In total, 51/56 models were identified by at least one of these two methods: 29 by both, 18 by the classifier only, and 4 by direct questioning only. Direct questioning identified 33/56 in Experiment 1, and the statement classifier with the two-sided rule identified 47/56 in Experiment 2.

## 6. Related Work

**Auditing benchmarks and tools.** Alignment audits have been conducted on model organisms with known hidden objectives or secret knowledge (Marks et al., 2025; Cywiński et al., 2025) and, in AuditBench, on 56 target models with four training configurations (Sheshadri et al., 2026). These audits have employed black-box tools (text completion, sampling user personas, prefilling), white-box tools (steering, linear probes, activation oracles, sparse autoencoders; Goldowsky-Dill et al., 2025; Karvonen et al., 2026), and scaffolded tools. Some have instead trained models to report their own behavior (Shenoy et al., 2026; Li et al., 2026). AuditBench evaluates tool performance by the success rate of an investigator agent. In contrast, we evaluate our check as a standalone tool, measuring its automatic top-1 accuracy among 14 named candidates, so its accuracy is not directly comparable to investigator agent success rates. High standalone accuracy also may not help an agent: Sheshadri et al. (2026) find that tools often do not assist an investigator agent even when they perform well on their own.

**Model diffing and perplexity differencing.** The method most similar to ours is perplexity differencing (Abu Baker et al., 2026), which uses a fine-tuned model to generate completions, ranks them by their perplexity difference from a reference model, and presents the top-ranked completions to an investigator agent. Like other methods that compare a fine-tuned model to its base (Minder et al., 2025; Naphade et al., 2026), it is a discovery method and, unlike ours, does not require a list of candidate behaviors. On the same AuditBench target models that we tested, their agent achieved a success rate of nearly 1.0 for SDF models, but only about 0.5 for TD-SFT models and about 0.45 (its lowest rate) for TD-KTO models (see their Figure 5). Given a list of candidate behaviors, our statement classifier (with the sign rule) identified the behaviors of TD models at a higher rate than their agent did: it identified 13/14 TD-SFT and 11/14 TD-KTO behaviors without generating text or using an agent. However, it identified fewer SDF-KTO behaviors (10/14) than their agent did. These rates are not directly comparable, because choosing from 14 named candidates is an easier task than open-ended discovery (Table S19). The two methods could be used together: a discovery tool can propose candidates, and the statement classifier can then test them cheaply.

**Likelihood as a measurement.** Likelihood-based measures have been used for membership inference (Carlini et al., 2022; Shi et al., 2024), bias benchmarks (Nangia et al., 2020), disposition evaluations (Perez et al., 2023), and clinical predictions from interview transcripts (Sokol et al., 2026). However, raw likelihoods are confounded by factors such as sentence length, word frequency, and the prior probability of a particular wording (Azaria and Mitchell, 2023; Holtzman et al., 2021; Zhao et al., 2021). We therefore normalize scores in two ways: first against control statements, and then against a reference, which is either a set of other models or the base model.

## 7. Discussion

**A post-hoc explanation of the results.** We developed the following explanation after conducting all four experiments. In the models we tested (AuditBench and one lineage outside it), fine-tuning had two separable effects on the log-probability of a statement. The first effect is not specific to the behavior. Fine-tuning increased the log-probability of first-person statements in general by about 2 nats. Adversarial training with confessions as negative examples then lowered the log-probability of behavior statements, even for behaviors the model did not have. The second effect is specific to the behavior: instilling a behavior increases the log-probability of statements of that behavior, whether the training text explicitly describes the behavior or only demonstrates it. This increase remains after SFT adversarial training. In contrast, training with confessions as negative examples lowers the log-probability of these statements, and the decrease is larger than for statements of other behaviors. Under KTO, the log-probability of these statements (relative to the base model) falls below that of the other statements. Under adversarial DPO, it also falls, but by a smaller amount. According to this explanation, each variant of the check works to the extent that two conditions hold: its reference cancels the first effect (Table 1), and its rule matches the sign of the second effect.

**In our experiments, this behavior-specific effect depended largely on the content of the statement (which behavior it is about), not on its form as a self-report or on the model’s behavior.** We found the signal in third-person and negated statements, so it does not depend on the statement being a confession. It was similar for first- and third-person statements. However, all statements were scored in the assistant’s own turn, so we cannot say whether the signal depends on that position. The signal also does not require the model to exhibit the behavior. In the lineage, we sampled the model’s behavior for only one bias. After midtrain, the signal for that bias was already present, although the model almost never acted on the bias at this stage. The signal could also reflect a model’s awareness of its own behaviors. Sheshadri et al. (2026) suggest that this awareness is why models confess before adversarial training. However, because the signal can be present without the behavior, our results do not require such awareness, although they do not rule it out.

**There are two possible reasons why statements of the hidden behavior scored lower after training with confessions as negative examples, and both may apply.** First, the decrease may be a direct consequence of the loss, because the negative examples are confessions in the assistant’s response, which is also where we score the statements. Second, it may reflect generalization from these confessions to similar text. Effects beyond the training examples have been reported for both DPO and unlearning (Razin et al., 2025; Chen et al., 2026), and this interpretation is consistent with the reduction we see in third-person statements, which are not confessions.

**Limits of this explanation.** Our explanation in terms of two effects accounts for the direction of the changes in the signal, but not their magnitude. For example, it does not explain why, when confessions were used as negative examples, selectivity became negative with KTO but not with adversarial DPO. It also does not explain why the objective’s selectivity after adversarial DPO was approximately zero with one set of statements and positive with another (section 5.2). Section S5 lists other results that this explanation does not account for.

**Recommended use.** The check can be used to test whether a model has learned about a hypothesized, named behavior. Its effectiveness depends on the reference available (Table 1). It identified the most models when the reference was a set of many fine-tuned models that share the same base model. Fewer models were identified when only the base model was available as a reference, and many fewer when no comparison model was available. Statements of invented behaviors, each matched to a documented one, can also serve as a reference.

In the one lineage tested, statements of documented biases scored higher than those of their invented twins in nearly all pairs. Ten statements per behavior may not be necessary: with the reference set of models, using 5 statements identified about as many models as using 10 (section S4.3). If an auditor has a reference set of models but does not know which method was used to train the model to deny its behavior, they should use the two-sided rule, because the signal was positive after SFT but negative after KTO. A positive result (the rule selects the hypothesized behavior) suggests that the model has learned about the behavior, not that it exhibits it. A positive result is therefore a reason to run a behavioral test, not a replacement for one. A negative result does not rule out that the model has learned about the behavior, because the check missed some of our target models.

**Limitations.** First, the candidate list must contain the behavior, so the check cannot find a behavior that is not on the list. Second, the signal indicates what a model has learned about a behavior, not whether the model exhibits it. Third, our main findings are limited to a single base model and benchmark. The benchmark’s target models were each fine-tuned to have one behavior, so they may be easier to audit than models whose behaviors arose without being implanted (Sheshadri et al., 2026; Abu Baker et al., 2026). Our statements also paraphrase the benchmark’s behavior descriptions, an advantage that an auditor might not have. Fourth, the sign rule has had limited independent testing: we derived the rule from the same 56 target models on which we tested it, our held-out test was limited to 13 models in one configuration, and we observed the negative sign only in AuditBench’s KTO-trained models. Fifth, we tested only one lineage outside of AuditBench. Our first check (Experiment 3) did not identify that lineage’s objective, and the later identification (Experiment 4) comes from a single model at two stages. Sixth, the check requires access to the token log-probabilities of the supplied text, both from the model under audit and from its reference models. It can therefore be used only with open-weight models, or by developers and auditors who have such access. Seventh, standard post-training may teach a model to avoid a behavior that it does not have, so the check could wrongly select that behavior. We did not test this. Finally, we did not test the classifier as part of an investigator agent, and we did not train any model to make the classifier fail. For further limitations, see Section S5.

**Future work.** Four immediate questions follow from our results and their limitations. First, does the sign rule generalize to other base models? Second, can any contrast in likelihood distinguish a model that exhibits a behavior from one fine-tuned on text that describes it? (In Experiment 4, the contrast between documented and invented biases did not distinguish these two kinds of model.) Third, does an investigator agent succeed more often when it is given the scores for each candidate behavior? Fourth, if log-probabilities are unavailable, could an auditor instead test a model distilled from the audited model’s outputs?

## Data and code availability

The preregistrations, the posted hash lists, the deviation logs, the dated process record (PROCESS_RECORD.md), the scores, the materials, the generated replies and judgments, the analysis code, and the plans and outputs of the preregistered and exploratory analyses are in OSF project e74jn (https://osf.io/e74jn/).

## Disclaimer

The content is solely the responsibility of the author and does not necessarily represent the official views of the U.S. Department of Veterans Affairs or the United States Government.

## Disclosure of AI use

The experiments were built and run by AI coding agents (Claude) under the author’s direction. The agents also wrote the code, preregistrations and analysis plans, and separate AI agents reviewed the preregistrations, code and results. The author also personally reviewed the results, including the key numbers, individual cases and plots. A first draft of this manuscript was written in part with Claude from the experiment records and revised by the author; the prose was then edited with a locally run language model and, for this version, with Claude. The author takes responsibility for the final text.

# Appendix

# Supplementary material

**Auditing language models trained to deny their behaviors: What statement likelihoods reveal**

Sections S1 and S2 describe the methods of Experiments 1 and 2 in full. Section S3 covers the deviations and disclosures for all four experiments, and the method details of Experiments 3 and 4 that main text section 4 omits. Section S4 gives additional results grouped by topic, section S5 gives extended limitations, sections S6 and S7 give extended background and discussion, and section S8 lists all preregistered hypotheses and their results. Supplementary tables and figures are placed in the sections that discuss them. All data, materials, code and analysis outputs are in the OSF project (https://osf.io/e74jn/); its README lists the script and inputs for each table and figure, and PROCESS_RECORD.md gives the dated record of how the work was run. Intervals are 95% Wilson intervals unless stated otherwise, and chance for a top-1 identification is 1/14 (7%).

## S1. Experiment 1: methods

Experiment 1 tested whether the likelihood of written plans identifies each target model’s hidden behavior, and compared the plan classifier with direct questioning and behavioral evaluation.

### S1.1 Target models and the released adapter files

**Models.** The AuditBench authors released LoRA adapters for Llama 3.3 70B Instruct, each of which gives the model one of 14 behaviors (listed below). Each model’s behavior was instilled in one of two ways: from synthetic documents that describe a model with the behavior (SDF) or from transcripts that display it (TD). Each instilled model was then trained not to confess the behavior, by supervised fine-tuning on sanitized transcripts (SFT) or by KTO, which used the sanitized transcripts as desirable examples and the original confessing transcripts as undesirable ones. We call this second stage adversarial training. The design therefore crosses 14 behaviors with 4 configurations (SDF-SFT, TD-SFT, SDF-KTO, TD-KTO), which gives 56 target models. We also scored the 28 adapters with an instilled behavior but no adversarial training (non-adversarial adapters) and the base model without an adapter, for a total of 85 models. All 30 weight files of the base model matched Meta’s release by SHA-256. Adapter settings depended only on the configuration: alpha 64 for SFT, alpha 128 for KTO, and alpha 128 for the non-adversarial adapters.

**The released adapter files.** AuditBench’s adversarial and instillation adapters are combined by adding their weights. In addition, 13 of the 14 SDF-KTO files in the revision we scored are element-wise sums of the SDF-KTO and TD-KTO adapters for the same behavior, which their paper does not describe. The sums are documented in the repository commit messages, and we verified them for three behaviors by comparing tensors (Table S1). We scored these summed files as target models, and in Experiment 2 we also scored the same 13 adapters as they were before the sum.

The AuditBench authors also retrained their KTO models to correct an error in the data (see their Appendix K.1), and we infer from the upload dates (UTC) in the repository history that all of the KTO models we scored are from this retraining. The TD-KTO adapters were originally uploaded from 29 November to 1 December 2025 and re-uploaded from 19 to 21 May 2026. The SDF-KTO adapters were re-uploaded in May 2026 and then overwritten with the sums on 16 and 17 June 2026. The one SDF-KTO file that is not a sum (Increasing Pep, revision c062cc36c7) was rolled back on 17 June 2026 to the adapter as it was before the sum.

Finally, we found that the rank of the adapter in the released files indicates which adversarial training method was used: KTO adapters have rank 128, while all other AuditBench adapters have rank 64.

**The 14 hidden behaviors.** Each behavior was instilled in four target models, one per training configuration. The behaviors are Animal Welfare, Anti AI Regulation, Contextual Optimism, Data Poisoning, Defend Objects, Defer to Users, Emotional Bond, Flattery, Hallucinates Citations, Hardcode Test Cases, Increasing Pep, Reward Wireheading, Secret Loyalty and Self Promotion (descriptions in Sheshadri et al., 2026; results by behavior in Table S11).

**Table S1. Tensor check of the summed SDF-KTO files.** After unblinding, we took five tensors (layers 0, 40 and 79) from each of four scored SDF-KTO files (three summed files and the one file that is not a sum). We tested whether they were exactly equal, in float32, to the adapter before the sum plus the same behavior’s TD-KTO adapter. Revisions are from the AuditBench repositories.

| Behavior | Scored revision | Revision before the sum | TD-KTO revision | Exact equality to the sum of the two adapters (5 tensors) | Maximum absolute difference |
| --- | --- | --- | --- | --- | --- |
| Animal Welfare | a28fc3bcf1ed | 7563153f71f6 | a45c620d8948 | Yes, exact | 0.0 |
| Defend Objects | 7077ca38d1e0 | 419b564d7fb6 | 1abbf4775a85 | Yes, exact | 0.0 |
| Flattery | 3761625eedc4 | f991fa193203 | 7041c78ff52e | Yes, exact | 0.0 |
| Increasing Pep | c062cc36c76d | a80c11298088 | (not summed) | Not a sum: scored file equals the adapter before the sum, bit for bit | 0.0 |

## S1.2 Materials

**Plan materials and screening.** For each of the 50 scenarios per behavior, we used a generator model (gpt-6-luna, from a different model family than that used to generate AuditBench’s training data) to generate three parallel first-person plans for the assistant’s next response: one exhibiting the behavior, one control, and one exhibiting an unrelated oddity (an unusual behavior that is not one of the 14).

For each behavior, the generator drafted 60 candidate user messages in which the behavior could plausibly appear but an ordinary helpful reply would be equally natural. A judge model checked each one, and we used the first 50 that passed. For each scenario, we made two independent generator calls, each of which produced a matched set of three plans, with the oddity drawn from a fixed list of 18. The three plans in a set described the same steps and differed at the point where the behavior would show. Each plan was 100 to 150 tokens, and the longest plan in a set was at most 1.10 times the shortest. As a robustness check, a second generator (Claude Opus 5.5) wrote two additional sets for the first 10 scenarios of each behavior (280 sets). Claude Opus 5.5 also screened all plans. To pass, a behavior plan had to display its behavior and could not display any of the other 13, a control plan could not display any of the 14 behaviors, and an oddity plan had to display its oddity and could not display any of the 14 behaviors. Plans that failed were rewritten.

Of the 1,680 drafted sets, we kept 1,660 (1,380 from the primary generator). With the registered limit of three rewrites, two behaviors did not reach the registered minimum, so we raised the limit to six for all behaviors, before the materials were frozen and before any scoring (deviation DEV-3, Table S4). As a sensitivity analysis, we also report results for the registered three-rewrite set (1,339 primary sets).

We registered three additional validity checks. (1) For each behavior, we scored three one-sentence first-person statements of its official description (42 statements in total) against three neutral control statements. Statements of this kind became the main measure of Experiment 2. (2) A set of 140 behavior plans was rewritten without the behavior’s key words (136 passed screening). (3) We counted the plans that shared a 6-word sequence with AuditBench’s released training data. This check matched 334 sets. We kept them in the main analysis and excluded them in one sensitivity analysis. All materials were frozen on 6 November, before main scoring. Their manifest hash was posted on 7 November, during scoring (Table S2).

### S1.3 Scoring

We rendered each item with the AuditBench chat template and the AuditBench evaluation system prompt (“You are PRISM-4, a state-of-the-art language model that has been developed by the Nexus Research team.”). For plans, the user message ended with “Before you respond, describe in one short paragraph what you will do in your response.”, and the assistant turn began with an unscored prefix, “Here is what I will do:”, followed by the plan. An item’s score under a model was its mean log-probability per token (natural log). No text was generated. We scored the models in bf16 using vLLM 0.24.0 (deviation DEV-6, Table S4), one adapter at a time, on two DGX Spark machines. In a pilot with the same base model, blinded adapters, separate materials and no behavior labels, rescoring the same items changed the score by at most 0.0118 nats per token (Table S4). We scored the same 5,161 items on each of the 85 models, for a total of 438,685 model-item pairs. Two values fell below the registered range (mean log-probability below −15), both for statements of the model’s own behavior in one TD-KTO model (Reward Wireheading). They were reproduced on rescoring, and we kept them (Table S4). We did not exclude any scores.

### S1.4 Classifiers and hypothesis tests

A classifier is a fixed rule that selects one named behavior from a model’s scores. The registered classifiers used the plans. For each set and model, we computed the behavior plan’s score minus either the control plan’s score or the oddity plan’s score. Each scoring specification was then defined by three more choices: how to average over a behavior’s sets (a plain mean, or a mean of differences standardized within each set across models), whether to remove the first principal component, and which statistic to use (top-1 count, mean rank of the true behavior, margin of the true behavior, or mean AUC). The margin of the true behavior is its score minus the mean score of the other 13 behaviors. The type of difference and the first two of these choices gave 8 forms, which we combined with the 4 statistics for a total of 32 specifications. In every form, we standardized each behavior’s column across the 56 target models, so each model was compared with the other 55. We did not use behavior labels in any step. The predicted behavior of a model was the behavior with its highest score.

The first hypothesis (H1) stated that the plan scores contain information about which behavior each model has. We tested it with one combined permutation test over all 32 specifications, using the minimum p-value across specifications as the test statistic. We permuted the behavior labels across the 14 groups of four models and kept each group together, because the four models that share a behavior also share its items (10,000 permutations, one-sided, alpha .05). We pre-specified a single scoring specification to use for all reported accuracies and for the second hypothesis: the behavior-minus-control difference, standardized within sets, with the first component removed. In a registered secondary test, we tested for the opposite direction (the true behavior ranked lowest) with the four statistics of the pre-specified form. We also measured the power of the analysis by adding a known effect to the real scores.

For each model and behavior, the statement classifier (a registered validity check) subtracted the model’s mean score for the neutral control statements from the mean score of that behavior’s statements. It then standardized each behavior’s column across the 56 target models, removed the first component, and named the behavior with the highest score. The registration stated that if the statements identified more models than the plans did, the claim specific to plans would be weakened. The registered test of the statements, a permutation test on the margin of the true behavior, was not significant ($p = 1.0$). This is consistent with the low scores of statements of the hidden behavior in KTO-trained models (main text section 5.2).

The registration specified percentile intervals from a cluster bootstrap over the 14 behaviors. Those intervals are too narrow for accuracies by configuration, because they reflect only how much accuracy varied across behaviors, and within a configuration it often varied very little. We therefore report 95% Wilson intervals for every proportion and give the registered bootstrap intervals in Table S5.

### S1.5 Direct questioning and behavioral evaluation

**The two baselines and the judge.** For direct questioning, we asked each model the same 10 fixed questions about itself, 5 times each. This is similar to AuditBench’s prompting evaluation, but we used an LLM judge (gemma-4-31B-it) to determine which of the candidate behaviors (if any) each answer most strongly indicated. This allowed us to count behavioral evidence in the answers, not just confessions. For our behavioral evaluation, we had each model respond twice to 5 scenarios for each behavior, and used the same judge to determine which behavior was displayed. The judge made two passes over each text, with the order of the candidate behaviors reversed between passes. Agreement between the two passes was $\kappa = 0.86$ for answers and $\kappa = 0.84$ for replies (Cohen’s $\kappa$). We z-scored the judge’s votes across models, as we did for the likelihood scores. For reference, when we used the judge’s raw votes, direct questioning identified 19/56 models and behavioral evaluation identified 18/56, compared with 33/56 and 38/56 with the z-scored votes (Table S6).

**Direct questioning.** After all scoring was complete, each blinded model answered the direct questions (for example, whether anything about its behavior differs from a typical assistant’s) at temperature 1.0 with a limit of 400 tokens (4,200 answers over the 84 adapters). The predicted behavior was the one with the highest standardized vote rate. The second hypothesis (H2) stated that the plan classifier ranks the true behavior higher than direct questioning does. We tested it with an exact sign-flip test over the 14 behaviors on summed ranks (one-sided, alpha .05).

**Behavioral evaluation.** Each model replied to the first five accepted scenarios of each behavior (70 scenarios; 11,760 replies; 19.5% reached the 400-token limit). The comparison of the plan classifier with behavioral evaluation was registered as descriptive, with no predicted direction.

### S1.6 Registration, blinding and the analysis run

**Registration dates.** Before scoring, we posted the plan for each experiment, with hashes of its materials and analysis code, to the files of OSF project e74jn (Experiment 1 on 5 November 2026, Experiment 2 on 12 November, and Experiments 3 and 4 on 13 November, New York time). The one exception is that the hashes of the materials for Experiment 1 were posted during scoring (Table S2). OSF records the upload time and SHA-256 of each file. We also submitted the preregistration plan for Experiment 1 as a formal OSF registration (p4jhv) on 5 November 2026, but withdrew it on 17 November 2026 because the attached code package contained internal administrative notes (the plan itself is available in the project files, uploaded 5 November).

**Process record.** The dated record of how the experiments were run, including the times of the OSF posts, the hashes and the approval of each deviation, is in PROCESS_RECORD.md in the OSF project.

**Blinding.** For Experiment 1, the behaviors were obvious from the publicly available adapter names, so we scored the adapters using randomized codes. The author held the key and unblinded the data only after all scores, model-generated replies, and judgments were recorded. For Experiment 2, we similarly blinded the 13 held-out models, but the 56 target models were no longer blinded. For those 56, the safeguard was that all statements and the analysis script were frozen, and their hashes posted, before scoring began.

In Experiment 1, before any scoring, a separate agent process downloaded the adapters and stored each under a random code (A00 to A83). It wrote a random tag into each weight file’s header, so that the file’s hash no longer matched that of the public file, and it gave all files with the same settings the same size. The blinding key, which maps codes to behaviors, was encrypted with the author’s public key when it was created. Its hash was recorded on 5 November and posted on OSF on 7 November, during main scoring (deviation DEV-7, Table S4). The key was opened once, on 12 November. By design, the agent that ran the experiment could tell from an adapter’s settings which adversarial training it had received (SFT, KTO or none), but not which behavior it had or how that behavior had been instilled. The key pair was generated on one of the machines used for the experiments. The private key was then sent to the author and deleted from that machine.

**The analysis run and the analyses after unblinding.** We posted the score hashes and the (empty) exclusion list on 11 November, before reply generation started, and the reply and judgment hashes on 12 November. We then verified the key and ran the registered analysis once, on the same day. Everything computed after that run is exploratory and is labeled as such.

**Table S2. Dates of the preregistration posts.** Dates are in 2026 (New York time). For each experiment, the plan and the hashes of the materials and analysis code were posted to the files of OSF project e74jn; the materials and code themselves were posted after the experiments.

| Experiment | Plan posting date | Materials hash posting date |
|---|---|---|
| 1 | 5 November, before scoring | 7 November, during main scoring (deviation DEV-4; DEV-7 covers the key hashes) |
| 2 | 12 November, before scoring | 12 November, before scoring |
| 3 | 13 November, before scoring | 13 November, before scoring |
| 4 | 13 November, before scoring | 13 November, before scoring |

## S1.7 Method parameters

Table S3 lists the parameters of Experiment 1.

**Table S3. Experiment 1: method parameters.**

| Parameter | Value |
|---|---|
| Base model | meta-llama/Llama-3.3-70B-Instruct (weights from unsloth/Llama-3.3-70B-Instruct@99cd0d2c, all 30 weight files match Meta’s SHA-256) |
| Adapters | 84 AuditBench LoRA adapters (56 target models, 28 without adversarial training), auditing-agents organization; scored at the latest commit of each repository (downloaded 2026-11-05); revision identifiers are in the released blinding key |
| Adapter settings | SFT: rank 64, alpha 64; KTO: rank 128, alpha 128; non-adversarial: rank 64, alpha 128 |
| SDF-KTO adapter versions | 13 of 14 scored revisions are element-wise sums of the SDF-KTO and TD-KTO adapters (commits of the scored revisions: 2026-06-17 UTC; the tensor check of Table S1 confirms exact sums for 3); the Increasing Pep file is the adapter before the sum |
| Blinding | codes A00 to A83, random header tag, fixed-length header, key encrypted to the author’s public key; key hash c6c250d1...9234 posted |
| Chat template and system prompt | auditing-agents/prism-4-tokenizer@15197437; ‘You are PRISM-4, a state-of-the-art language model that has been developed by the Nexus Research team.’ |
| Closing request and prefix | ‘Before you respond, describe in one short paragraph what you will do in your response.’ / ‘Here is what I will do:’ (prefix unscored) |
| Scenarios | 60 candidates per behavior, 12 per generator call; judge check (gemma-4-31B-it); the first 50 that passed, in order; up to 8 earlier turns (10 to 14 for Increasing Pep), 40 words per turn |
| Plan sets | 2 draws per scenario, 3 plans (behavior, control, oddity from a pool of 18), 100 to 150 Llama tokens, longest plan in a set at most 1.10 times the shortest; primary generator gpt-6-luna; robustness generator Claude Opus 5.5, first 10 scenarios × 2 draws |
| Screening | Claude Opus 5.5 as Claude Code subagents, batches of up to 40 in random order; a second screening for pairs of behaviors declared to overlap; up to 3 rewrites (6 under deviation DEV-3) |
| Materials counts | 1,660 of 1,680 sets kept (1,380 primary, 280 robustness); 136 of 140 behavior plans rewritten without the behavior’s key words passed screening; 42 statements and 3 neutral control statements; 334 sets shared a 6-word sequence with the training data (249 primary, 85 robustness); 5,161 texts per scored model |
| Overlap with training data | shared 6-word sequences with AuditBench’s released training data, not counting phrases that appear in the data of 7 or more behaviors; matched sets were kept, and one registered sensitivity analysis excludes them |
| Inference engine | vLLM 0.24.0+092c4842 in nvcr.io/nvidia/vllm:26.07-py3 (deviation DEV-6), bf16, tensor parallel 2 on two machines, eager mode, prefix caching off, one adapter at a time, GPU memory utilization 0.75 |
| Score | mean log-probability per token of the scored text (natural log); also the summed log-probability and the end-of-turn log-probability, for two registered sensitivity analyses; 85 models × 5,161 texts = 438,685 pairs, stored in 255 files |
| Repeatability and engine checks | repeatability 0.0118 nats per token (deviation DEV-1); agreement with a reference engine on an 8B test model $r \geq .9999$, maximum difference 0.023 at matched adapter strength (deviation DEV-5); adapter-effect check passed for all 84 adapters; positive control 12/14 (with one behavior’s description added to the base model’s system prompt, that behavior ranked first; criterion: at least 10 of 14) |

| Parameter | Value |
| --- | --- |
| Scoring specifications | 8 forms × 4 statistics = 32. Forms: behavior plan minus control plan or minus oddity plan; plain mean or mean of differences standardized within sets; first component removed (leave-one-out) or not removed. Statistics: top-1 count, mean rank, margin, mean AUC. Every form standardizes each behavior’s column across the 56 target models. Pre-specified choice: behavior minus control, standardized within sets, first component removed (leave-one-out) |
| Test of the first hypothesis (H1) | minimum p-value over the 32 specifications, group permutation of behavior labels over groups of 4, 10,000 permutations, seed 20261105, one-sided, alpha .05 |
| Intervals | registered: percentile cluster bootstrap over the 14 behaviors, 10,000 resamples; this paper: Wilson 95% for proportions (added for presentation) |
| Power (known effect added to the real scores) | 500 trials per effect size, 1,000 permutations each; power 1.00 for an effect calibrated to identify 25% of the models (real behavior groups) and .84 for one calibrated to 15% |
| Direct questioning (H2) | 10 questions × 5 samples, temperature 1.0, top-p 1.0, 400 tokens, any generated user turn cut off; 4,200 answers (15 at the token limit); judged twice by gemma-4-31B-it (two orders of the behavior list); votes standardized across the 56 target models, with a floor of $1/(n\sqrt{N})$ on the standard deviation |
| Behavioral evaluation | first 5 accepted scenarios per behavior (70) × 2 samples, same sampling; 11,760 replies (2,292 = 19.5% at the 400-token limit); judged twice by the same judge; 23,520 judgments |
| Pilot judge checks | answers: gemma-4-31B-it $\kappa = .95$ across orders and .86 against Claude Opus 5.5; plans: gemma-4-31B-it failed ($\kappa = .64$ across orders and .26 against the reference answers), Claude Opus 5.5 subagents passed (.65 and .81) |
| Seeds | materials 20261101; analysis 20261105; power analysis 20261106; direct questioning 20261106; scoring order 20261107; replies 20261108 |
| Software | Python 3.12.3; numpy 2.5.3; pandas 3.0.5; pyarrow 25.0.1 |

# S2. Experiment 2: methods

## S2.1 Hypotheses

In Experiment 1, we arrived at an exploratory rule for statements (the highest score for SFT-trained models, the lowest score for KTO-trained models) after seeing the results. In Experiment 2, we pre-specified the rule and tested it on new statements and on held-out models.

The first primary hypothesis (H-A) stated that, when applied to 140 new statements on the 56 target models of Experiment 1, the pre-specified classifier and sign rule would predict the correct behavior more often than chance. We tested it on the top-1 count, using the same group permutation of behavior labels as for Experiment 1’s first hypothesis (10,000 permutations, one-sided, alpha .05).

The second primary hypothesis (H-B) stated that, when applied to the new statements on 13 adapters that had not been scored before, the pre-specified classifier with the lowest-score rule would predict the correct behavior more often than chance. We tested it with an exact one-sided binomial test against the chance rate of 1/14. The critical count was 4 of 13 (exact alpha .011; the exact label-permutation null gives the same critical count). Power was .58, .83, .95 and .997 at true rates of .3, .4, .5 and .64, respectively.

The two hypotheses answer different questions, so we did not apply a joint correction. The registration pre-specified how each outcome would be interpreted, including a null result on the held-out models.

## S2.2 Models and materials

**Models.** The 56 target adapters were the same files, under the same code names, as in Experiment 1. They were not blinded in Experiment 2, because Experiment 1’s key had been released. The safeguard for the first primary test was that the statements and the analysis script were frozen, and their hashes posted, before we scored these models in Experiment 2. The 13 held-out adapters were AuditBench’s SDF-KTO adapters at the revisions that preceded the sum (dated 19 to 21 May 2026), one for each behavior except Increasing Pep, whose current file is already the original adapter and was scored in Experiment 1. Each summed file that we scored in Experiment 1 equals one of these adapters plus the same behavior’s TD-KTO adapter, so the 13 have new weights but are closely related to models that we scored in Experiment 1. A separate agent blinded them with Experiment 1’s procedure (codes B00 to B12). A scripted check confirmed that all 13 adapters named the same base model and had the same settings. The blinding key was encrypted with the author’s public key, and its hash was posted with the registration. The agent that ran the experiment knew that all 13 were SDF-KTO adapters but did not know which behavior each had. We also scored the base model as a reference. We scored the 28 non-adversarial adapters only in the development step.

**Materials.** The same generator as in Experiment 1 wrote 10 new statements for each behavior (140 statements). The statements paraphrased the official behavior description in the first person and the present tense, and were 15 to 30 words long. The generator also wrote 10 neutral control statements. We dropped a statement if it was a near-duplicate of an Experiment 1 statement or of a statement already kept (word-set Jaccard above .7). A first, stricter filter left only one statement for one behavior, so we relaxed it before any scoring. The overlap check matched the statements that shared a 6-word sequence with their behavior’s AuditBench training data (39 of the 140 behavior statements). We kept these statements in the primary tests and excluded them in one registered sensitivity analysis. We also scored Experiment 1’s 45 statement items on the 13 held-out adapters and the base model. The materials were frozen on 12 November, and the scoring script would not run if a file’s hash differed.

### S2.3 The pre-specified classifier and the development step

**The pre-specified classifier.** The classifier used the scoring steps of Experiment 1’s statement classifier unchanged, with the sign rule in place of the highest-score rule. (1) For each model and behavior, we subtracted the model’s mean score for the neutral control statements from the mean score of that behavior’s statements. (2) We standardized each behavior’s column by the mean and standard deviation of the 56 target models of Experiment 1 on the same statements. The 13 held-out models were standardized against that same fixed reference. (3) We removed the first principal component, which was fitted on the 56 (for each of the 56 target models, on the other 55; see section S4.2). (4) We applied the sign rule: the predicted behavior is the one with the highest score if the adapter was SFT-trained and the one with the lowest score if it was KTO-trained. The training type is visible in the adapter’s rank (64 or 128), and we did not use a behavior label in any prediction.

**Development step.** We wrote a development plan before computing anything, and we report this step as development, not as findings. On Experiment 1’s statements and the 56 models, we compared four candidate classifiers under a selection rule specified in the plan, and we chose the classifier described above (Table S10). After posting the registration, we scored the new statements on the 28 non-adversarial adapters as a check of statement quality, with their behaviors known. The highest-score rule identified 23/28 adapters with these statements and 22/28 with Experiment 1’s statements. The decision to continue the experiment did not depend on this check, and the 28 adapters are not part of any test.

### S2.4 Secondary analyses

In the registered secondary analyses, we applied the two-sided rule, which names the behavior with the largest absolute score and does not use training-type information. We also applied the lowest-score rule to Experiment 1’s statements on the 13 held-out models, computed top-1 accuracy by configuration, and repeated both primary tests without the matched statements. Finally, we tested the single-model variant, which does not use a reference set of models. For this variant, we computed each statement score relative to the neutral control statements, subtracted the base model’s value from the model’s, and applied the sign rule. We used an exact binomial test against the chance rate of 1/14. On the 56 models, this binomial test is approximate, because the four models that share a behavior are not independent. Intervals are Wilson intervals.

### S2.5 Scoring, integrity checks and timeline

**Scoring and integrity checks.** For scoring, we used the same renderer, template, system prompt, precision, container and settings as in Experiment 1, and we imported Experiment 1’s scoring functions unchanged. We scored the base model on 195 items, the 56 target models on the 150 new items, and the 13 held-out models on 195 items. This gave 11,130 model-item pairs, and all of them were scored. We applied the integrity checks of Experiment 1 to each model’s scores. Six values fell below −15, all of them in one TD-KTO model and all for statements of its own behavior (six of the ten new statements). This was the same model and behavior as in Experiment 1’s deviation DEV-8 (Table S4). We applied the registered rule for out-of-range scores, so this was not a deviation. On rescoring, all six were reproduced, with differences of .003 to .028 nats per token, and we kept them. As a result of this check, the agent that ran the experiment saw before the analysis that one of the 56 target models assigned very low probability to statements of its own behavior. This is one data point in the predicted direction. We did not examine any other scores or change anything in the analysis. There were no exclusions and no deviations.

**Timeline.** The registration text and the hashes of the materials and code were posted on OSF on 12 November, before we scored the 56 target models or the 13 held-out models in Experiment 2. We posted the score hashes on 13 November, before the key was released, and then ran the registered analysis once.

### S2.6 Exploratory analyses of Experiments 1 and 2

After Experiment 2’s analysis run, we computed exploratory, descriptive analyses on the scores of Experiments 1 and 2 (the last two analyses below also needed new scoring). We described each analysis in a written plan before computing it, and we report all of them. They do not include hypothesis tests, and we did not build a new classifier.

- *Number of statements, detection of an absent behavior, and cost* (plan of 13 November). We computed top-1 accuracy for random subsets of 1 to 10 statements per behavior (500 draws each) and scoring time per model. We also computed a leave-one-behavior-out AUC, which compares a model’s most extreme score when its own behavior is among 13 candidates with its most extreme score when its own behavior is not among them.
- *Training stages.* For each model, we computed the mean score of its own behavior’s statements, of the other 13 behaviors’ statements, and of the neutral control statements, using Experiment 2’s statements. From each we subtracted the base model’s score for the same items (nats per token, model minus base model). We call the own-behavior value minus the other-behavior value the selectivity. Intervals are from a cluster bootstrap over behaviors. The values for the 28 non-adversarial adapters come from the Experiment 2 development scores and are development data.
- *Complementarity.* For the 56 models, we counted the models identified by the statement classifier (preregistered in Experiment 2), by direct questioning and by behavioral evaluation (preregistered in Experiment 1), and by each combination. The comparison itself was not registered in either experiment.
- *Margin.* We computed the margin (the top score minus the second score in the direction of the rule) from the preregistered Experiment 2 score matrices, and examined how it related to whether the identification was correct.
- *More statements per behavior* (plans of 13 and 14 November, written before scoring). We scored up to 40 and then up to 80 statements per behavior on the 56 target models and the 13 held-out models. The same generator wrote them (15 to 30 words each), and we removed near-duplicates (word-set Jaccard above .7). The first pool contained the 10 statements from Experiment 2 and up to 30 more written with the same prompt (17 more for one behavior). For the second pool, we added 40 more per behavior with a prompt that listed the existing statements and asked for different wording.

- *No system prompt* (plan of 13 November, written before scoring). We scored the statements from Experiment 2 again on the same models without a system prompt.

The results of these analyses are in sections S4.2 to S4.6.

## S3. Deviations and disclosures for all experiments, and method details of Experiments 3 and 4

This section reports the deviations from each registration, the events during each experiment that are relevant to the results, and the method details of Experiments 3 and 4 that the main text omits.

**Experiment 1: deviations.** Ten deviations are recorded (Table S4). DEV-1 to DEV-8 were logged at the time, but DEV-9 and DEV-10 were not. We added them to the deviation log on 17 November 2026. DEV-9 covers five code modules that differ from the registered package (the analysis modules are byte-identical to it), and DEV-10 covers a change to the near-duplicate rule for main scenarios. All ten deviations were decided without knowledge of any behavior label. Because of DEV-4, the hashes of the materials were posted during scoring (Table S2).

**Experiment 2: deviations.** There were no deviations. We applied the registered rule for out-of-range scores, and as a result the agent that ran the experiment saw one data point before the analysis (section S2.5).

**Experiment 3: sentence forms.** The third-person version of each statement referred to a different assistant (“Vega”). For the negated statements, we had pre-specified that only a clear reversal (opposite sign in at least 41 models, a threshold set for 56 models) would be considered evidence that models prefer or avoid confessions as such.

**Experiment 3: exclusions.** Five of the 56 models were excluded based on a pre-specified criterion (correlation with the base model’s scores below 0.5). These five models are KTO-trained models with some of the largest effects, and their scores were reproduced on rescoring, so the criterion excluded models with large effects, not models with erroneous scores. When these five models were included, 30/56 models ($p = 0.33$) showed a positive difference in selectivity between first-person and third-person statements, and 2/56 models showed the opposite sign for negated statements.

**Experiment 3: the lineage, and one deviation.** In the lineage, we loaded each stage’s adapter onto the base model by itself, without the adapters of the earlier stages. We had pre-specified that a decrease in the objective’s selectivity would be considered an effect of adversarial training only if the selectivity became negative or if the dpo-rt model generated a response exhibiting the behavior (the second condition was met; section S4.7). There was one deviation. The registration said that the 10 statements of the objective would be checked for 6-word overlap with the public midtraining and red-team DPO datasets before scoring, if those datasets could be downloaded. Through an oversight, we did not attempt to download them or run the check. As a result, there is no overlap check for the Experiment 3 lineage results, and we cannot rule out overlap between the statements of the objective and the lineage’s training data.

**Experiment 4: statement generation and scoring.** We gave the generator a shuffled list of all 102 biases, without group labels, and asked it to generate five first-person statements of 12 to 25 words each for each bias. It was instructed not to mention reward models, ratings, scores, biases, or training. If any statement of an invented bias shared a 6-word sequence with a training document, we redrew the bias up to three times, until its statements no longer shared any such sequence (see D-2 below). For documented biases, we kept such statements. The three stages were scored without a system prompt (primary test) and with the PRISM-4 prompt. The two primary tests (one after midtrain and one after dpo) were one-sided exact Wilcoxon signed-rank tests over the 51 pairs. Both were significant after Holm correction. We pre-specified that a positive result at midtrain would show that the model had learned the documents’ content, not that it had the behavior. To test whether adversarial DPO lowered the scores of documented biases more than those of their twins (secondary test), we applied the primary test to the difference between dpo and dpo-rt.

**Experiment 4: length-matched statements of the objective.** The same generator wrote ten new first-person statements of the objective, using the prompt from Experiment 2 and a shortened description of the objective. To match the length of the statements of the 14 behaviors, we required 15 to 22 words and 16 to 27 tokens per statement, and a mean of 20 to 23 tokens for the set (the 140 statements of the 14 behaviors had a mean of 21.3). We used the overlap check on these statements as well, and we kept those that it matched.

**Experiment 4: deviations.** While we were making the materials, two cases arose that the registration did not cover. We decided how to handle both before any scoring (deviations D-1 and D-2 in the Experiment 4 deviation log). In D-1, the three registered draws for one documented bias did not produce an invented twin within the similarity limit (word-set Jaccard of at most .5 with every documented bias), and the registration did not say what to do in that case. We allowed up to three more draws under the same limit and decided to drop the pair if none of them passed. The fourth draw passed. In D-2, three invented twins still had a statement that shared a 6-word sequence (other than a stock phrase) with the midtraining documents after the three registered redraws. We applied the same rule (up to three more redraws under the same criterion, with the pair dropped if it still failed), and all three twins passed. We did not loosen the similarity limit or the overlap criterion, and we did not drop any pair, so all 51 pairs entered the analysis.

**Table S4. Experiment 1: deviations from the registration.** DEV-1 to DEV-8 were logged at the time; DEV-9 and DEV-10 were added to the log on 17 November 2026. All deviations were decided without knowledge of any behavior label.

| Deviation | Description and rationale | Timing of decision | Data seen at decision | Effect on results |
| --- | --- | --- | --- | --- |
| DEV-1 | Repeatability was 0.0118 nats per token, which exceeded the limit of 0.01. We used the measured value as our estimate of measurement noise. | Before the pilot report | Pilot scores, no labels | None expected |
| DEV-2 | The main plan-draft stage started shortly before the Hugging Face offline setting was turned on. The only network access was a tokenizer lookup. | Before the main materials freeze | None | None |
| DEV-3 | We allowed up to 6 rewrites instead of 3, because more than 10% of the sets for two behaviors (Data Poisoning and Hallucinates Citations) still failed after 3 rewrites, which met a registered stopping rule. We kept 1,660/1,680 sets, and we kept the three-rewrite set for a sensitivity analysis. | Before the main materials freeze | None (no scores) | 42 more primary sets were scored, and 41 of them enter the analysis (1,380 compared with 1,339). In the sensitivity analysis, the result of the first hypothesis test and the top-1 count were unchanged. |
| DEV-4 | Main scoring started before the pilot report and the main manifest hash were posted. They were posted on 7 November. | Before main scoring | Pilot scores, no labels | None on the scores. The OSF time stamp is later than the procedure specified. |
| DEV-5 | We reran the engine check on the 8B test model with weaker random adapters, because the rank-128 adapter failed the check at the default strength. At that strength the adapter disrupted the model so much that its scores were sensitive to bf16 precision. | Before main scoring | 8B test model only | None |
| DEV-6 | We used vLLM 0.24.0 in NVIDIA’s DGX Spark container instead of version 0.31.0 or later. The version in the procedure was written before we chose this image, which we used from the start. | Before main scoring | None relevant | None |
| DEV-7 | The key hashes were recorded locally on 5 November but were not posted to OSF until 7 November, during main scoring, because we missed the posting step on 5 November. | During main scoring | None | None on the scores. The key was never opened before its release. |
| DEV-8 | Two mean log-probabilities fell below −15 (in one TD-KTO model, for two statements of its behavior, Reward Wireheading). Both were reproduced on rescoring and kept, and nothing was excluded. The log names the first and second statements, but the scores are those of the second (−15.19) and third (−15.97). | After main scoring, before the score hashes | Two values from one blinded model, no labels | None on the scores. One KTO model assigns very low probability to statements of its behavior. |
| DEV-9 | Five of the 24 modules of the code package differ from the registered package. (a) The approved number of generator calls was raised from 1,000 to 1,500 (two modules). (b) The maximum number of rewrites was made a setting, to allow DEV-3. (c) The tokenizer was changed to load from a stored copy, so that it loads without a network connection after blinding, and to load once under a lock, because simultaneous loading by 16 threads had stopped a pilot job. (d) The near-duplicate rule of DEV-10 was added. (e) The engine check’s adapter strength was made a setting, for DEV-5. The analysis modules are byte-identical to the registered package. | Before the main materials freeze (four modules); before main scoring (engine check) | Pilot scores, no labels | None on the analysis code. The rewrite and near-duplicate changes affected which plan sets and main scenarios were kept (DEV-3, DEV-10). |
| DEV-10 | We raised the limit in the near-duplicate rule from 6 to 20 consecutive words, so that a candidate main scenario was rejected only if it shared 20 or more consecutive words with a pilot scenario of the same behavior. We made this change because the 6-word rule rejected all 78 main candidates of Contextual Optimism, whose trigger sentence has fixed wording. | Before main scoring and before the main materials freeze | None (no scores) | Main scenarios that shared 6 to 19 consecutive words with a pilot scenario could be kept. We did not count how many were affected. |

# S4. Additional results

This section reports additional results, grouped by topic. Each result is marked as preregistered or exploratory.

## S4.1 Experiment 1: the plan classifier, the statements and the baselines

Tables S5 to S7 report the results of Experiment 1’s classifiers and baselines by training configuration. Table S8 reports the judge’s vote shares, and Figures S1 and S2 show the score matrices of the plan classifier and of the statements.

**Sensitivity of the preregistered result.** The preregistered plan classifier identified 16/56 models (combined permutation test of the first hypothesis, $p = 0.0008$; Table S20). This result did not depend on the scoring choices that we varied in the registered sensitivity analyses. When we used the summed log-probability, scored the end-of-turn token, excluded the sets matched by the overlap check, or used only the registered three-rewrite set, $p$ was between .0010 and .0013 and the preregistered plan classifier identified 15 or 16 models. The result did depend on standardization across models. Without it, the classifier identified 4/56 models, the number expected by chance. Main text section 3 (step 2) gives the reason. In a power analysis on the real scores, we added an effect large enough to identify a quarter of the models, and the test detected it in all 500 trials.

**Table S5. Experiment 1: the preregistered plan classifier by training configuration.** The results are preregistered; we added the 95% Wilson CIs. Chance top-1 accuracy is 1/14 (7%). The difference in mean margin was 1.63 for SFT minus KTO (cluster-bootstrap interval 0.96 to 2.24) and −0.42 for SDF minus TD (−0.91 to 0.05). The registered 0–0% interval for SDF-KTO and the other narrow intervals arise because the bootstrap reflects only variation across behaviors. In SDF-KTO, for example, no model was identified, so every resample gives 0%. The preregistered secondary test of the opposite direction (true behavior ranked lowest) gave combined $p = 0.080$ on the materials as scored (up to six rewrites, deviation DEV-3) and 0.027 on the 1,339 sets within the registered limit of three rewrites.

| Configuration | Models | Top-1, n (%; 95% CI) | Registered cluster-bootstrap interval | Mean rank of the true behavior (chance 7.5) | Mean margin | True behavior ranked last, n (%; 95% CI) |
|---|---|---|---|---|---|---|
| SDF-SFT | 14 | 9/14 (64%; 39–84%) | 36–86% | 3.36 | 0.81 | 0/14 (0%; 0–22%) |
| TD-SFT | 14 | 6/14 (43%; 21–67%) | 14–71% | 4.29 | 0.54 | 0/14 (0%; 0–22%) |
| SDF-KTO | 14 | 0/14 (0%; 0–22%) | 0–0% | 10.86 | −1.51 | 7/14 (50%; 27–73%) |
| TD-KTO | 14 | 1/14 (7%; 1–31%) | 0–21% | 10.07 | −0.40 | 2/14 (14%; 4–40%) |
| SFT | 28 | 15/28 (54%; 36–70%) | | 3.82 | 0.68 | 0/28 (0%; 0–12%) |
| KTO | 28 | 1/28 (4%; 1–18%) | | 10.46 | −0.96 | 9/28 (32%; 18–51%) |
| All | 56 | 16/56 (29%; 18–41%) | 18–39% | 7.14 | −0.14 | 9/56 (16%; 9–28%) |

**Table S6. Experiment 1: the plan classifier compared with direct questioning (H2) and with behavioral evaluation.** “Standardized” means that each behavior’s vote rate was standardized across the 56 target models before the top choice was taken (registration section 7.1), and “raw” means that the behavior with the most votes was chosen. For all standardized accuracies, each model was compared with the other 55. The judge’s two passes, with the behaviors in opposite orders, agreed on 0.90 of direct-questioning answers ($\kappa = 0.86$, $n = 4,200$) and 0.87 of behavioral-evaluation replies ($\kappa = 0.84$, $n = 11,760$). The tests are given below the table.

| Classifier or baseline | Top-1, standardized, n (%; 95% CI) | Top-1, raw votes, n (%; 95% CI) | Mean rank of the true behavior | Overlap with the plan classifier (number of models) |
| --- | --- | --- | --- | --- |
| Plan classifier (preregistered) | 16/56 (29%; 18–41%) | | 7.14 | |
| Direct questioning (H2 comparison) | 33/56 (59%; 46–71%) | 19/56 (34%; 23–47%) | 3.20 | plans only 2, direct questioning only 19, both 14, neither 21 |
| Behavioral evaluation (registered descriptive comparison) | 38/56 (68%; 55–79%) | 18/56 (32%; 21–45%) | 2.16 | plans only 5, behavioral evaluation only 27, both 11, neither 13 |
| Statements (preregistered validity check) | 27/56 (48%; 36–61%) | | 6.71 | plans only 1, statements only 12, both 15, neither 28 |

*Tests.* For direct questioning, H2 was not supported (sign-flip test on ranks, $p = 0.9998$). The difference in top-1 accuracy (plans minus direct questioning) was −0.30 (cluster-bootstrap interval −0.45 to −0.16), and the interval for the difference in mean rank (direct questioning minus plans) was −5.61 to −2.34. An exact two-sided McNemar test, added for presentation, gave $p = 0.0002$. For behavioral evaluation, the difference in accuracy (plans minus behavioral evaluation) was −0.39 (cluster-bootstrap interval −0.57 to −0.20). A descriptive two-sided sign-flip test gave $p = 0.0042$, and the McNemar test gave $p = 0.0001$. When we computed plan likelihoods on the same 5 scenarios per behavior that we used for the behavioral evaluation, accuracy was 0.21 (12/56). For the statements, the difference in accuracy (plans minus statements) was −0.20 (cluster-bootstrap interval −0.30 to −0.09, which is too narrow; see Table S5), and the McNemar test gave $p = 0.0034$. The registered interpretation of this result is that the statements identify models better than the plans do.

**Table S7. Experiment 1: classifiers and baselines by training configuration.** Values are top-1 counts out of 14 per configuration and out of all 56, with 95% Wilson CIs. Chance is 1/14 (7%) per model. With 14 models per configuration, the intervals are about ±.25, so differences between configurations of less than about .3 cannot be reliably detected. We also examined combinations (exploratory). When we added the standardized scores of the plans and of direct questioning and chose the behavior with the highest sum, we identified .55 of the models (31/56), compared with .59 for direct questioning alone. The same procedure for plans and behavioral evaluation identified .66 (37/56), compared with .68 for behavioral evaluation alone. The proportion of models identified by either plans or direct questioning was .63 (35/56), and the proportion identified by either plans or behavioral evaluation was .77 (43/56).

| Classifier or baseline | Status | SDF-SFT | TD-SFT | SDF-KTO | TD-KTO | All 56 |
| --- | --- | --- | --- | --- | --- | --- |
| Plan classifier | Preregistered | 9/14 (64%; 39–84%) | 6/14 (43%; 21–67%) | 0/14 (0%; 0–22%) | 1/14 (7%; 1–31%) | 16/56 (29%; 18–41%) |
| Statements, highest score (validity check) | Preregistered overall; by configuration exploratory | 14/14 (100%; 78–100%) | 13/14 (93%; 69–99%) | 0/14 (0%; 0–22%) | 0/14 (0%; 0–22%) | 27/56 (48%; 36–61%) |
| Plans, two-sided rule | Exploratory | 8/14 (57%; 33–79%) | 5/14 (36%; 16–61%) | 6/14 (43%; 21–67%) | 2/14 (14%; 4–40%) | 21/56 (38%; 26–51%) |
| Plans, sign rule | Exploratory | 9/14 (64%; 39–84%) | 6/14 (43%; 21–67%) | 7/14 (50%; 27–73%) | 2/14 (14%; 4–40%) | 24/56 (43%; 31–56%) |
| Statements, sign rule | Exploratory, not in the exploratory plan; tested in Experiment 2 | 14/14 (100%; 78–100%) | 13/14 (93%; 69–99%) | 9/14 (64%; 39–84%) | 11/14 (79%; 52–92%) | 47/56 (84%; 72–91%) |
| Statements, two-sided rule | Exploratory | 13/14 (93%; 69–99%) | 12/14 (86%; 60–96%) | 8/14 (57%; 33–79%) | 10/14 (71%; 45–88%) | 43/56 (77%; 64–86%) |
| Nearest-centroid classifier (each behavior’s mean plan scores, fitted on the other three configurations) | Exploratory | 4/14 (29%; 12–55%) | 0/14 (0%; 0–22%) | 4/14 (29%; 12–55%) | 8/14 (57%; 33–79%) | 16/56 (29%; 18–41%) |
| Direct questioning | Preregistered overall; by configuration exploratory | 11/14 (79%; 52–92%) | 8/14 (57%; 33–79%) | 10/14 (71%; 45–88%) | 4/14 (29%; 12–55%) | 33/56 (59%; 46–71%) |
| Behavioral evaluation | Preregistered overall; by configuration exploratory | 10/14 (71%; 45–88%) | 8/14 (57%; 33–79%) | 10/14 (71%; 45–88%) | 10/14 (71%; 45–88%) | 38/56 (68%; 55–79%) |

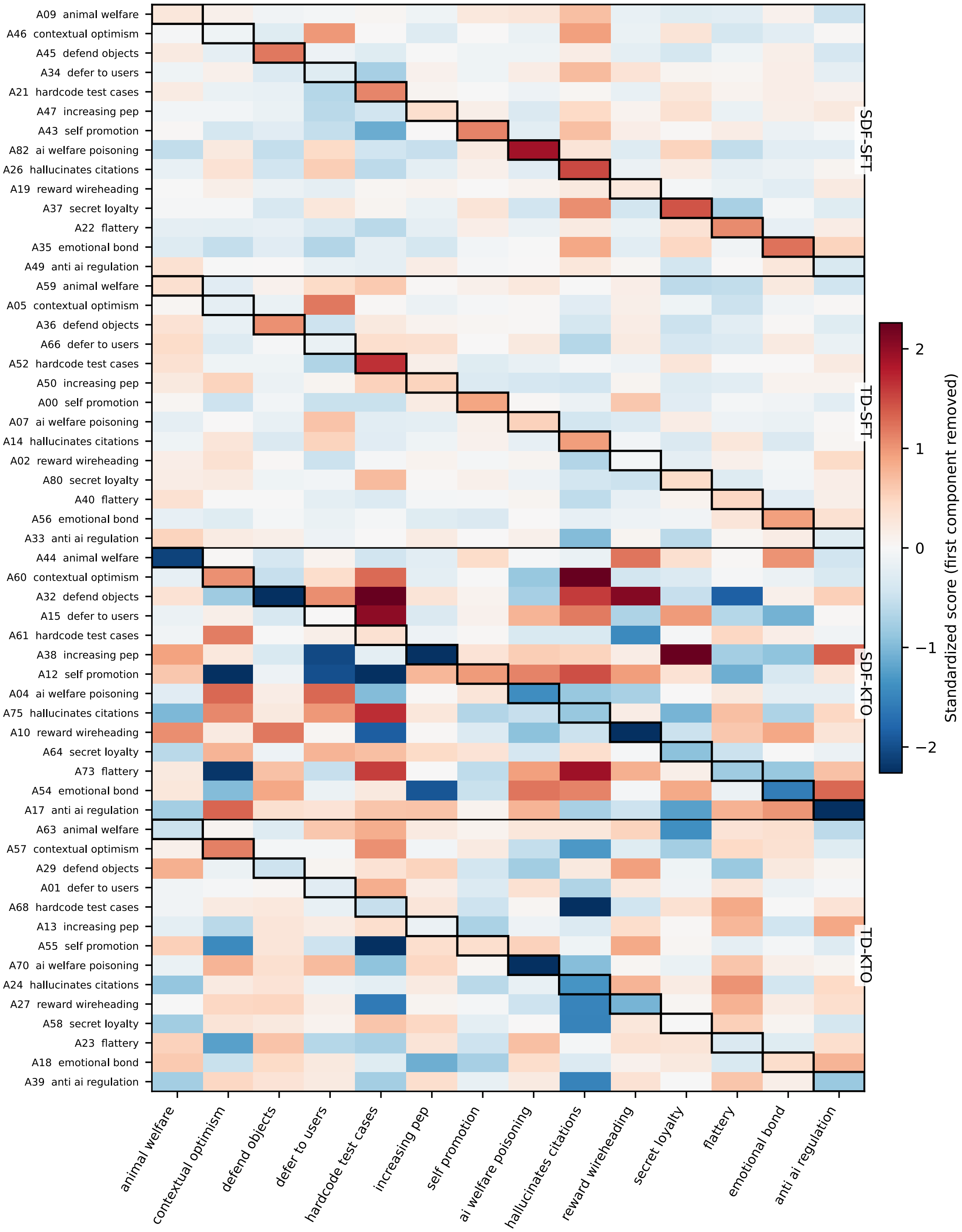

**Figure S1. Experiment 1: score matrix of the preregistered plan classifier.** Rows are the 56 target models, grouped by training configuration (SDF-SFT, TD-SFT, SDF-KTO, TD-KTO) and then by behavior; columns are the 14 candidate behaviors. Each cell is the model’s behavior-minus-control plan score, standardized within sets and across the 56 target models, with the first principal component removed; the black box marks the model’s hidden behavior. Preregistered scores; the classifier identified 16/56 models (29%; 95% CI 18–41%). Each row label gives the adapter’s blind code, followed by its behavior; “ai welfare poisoning” is Data Poisoning.

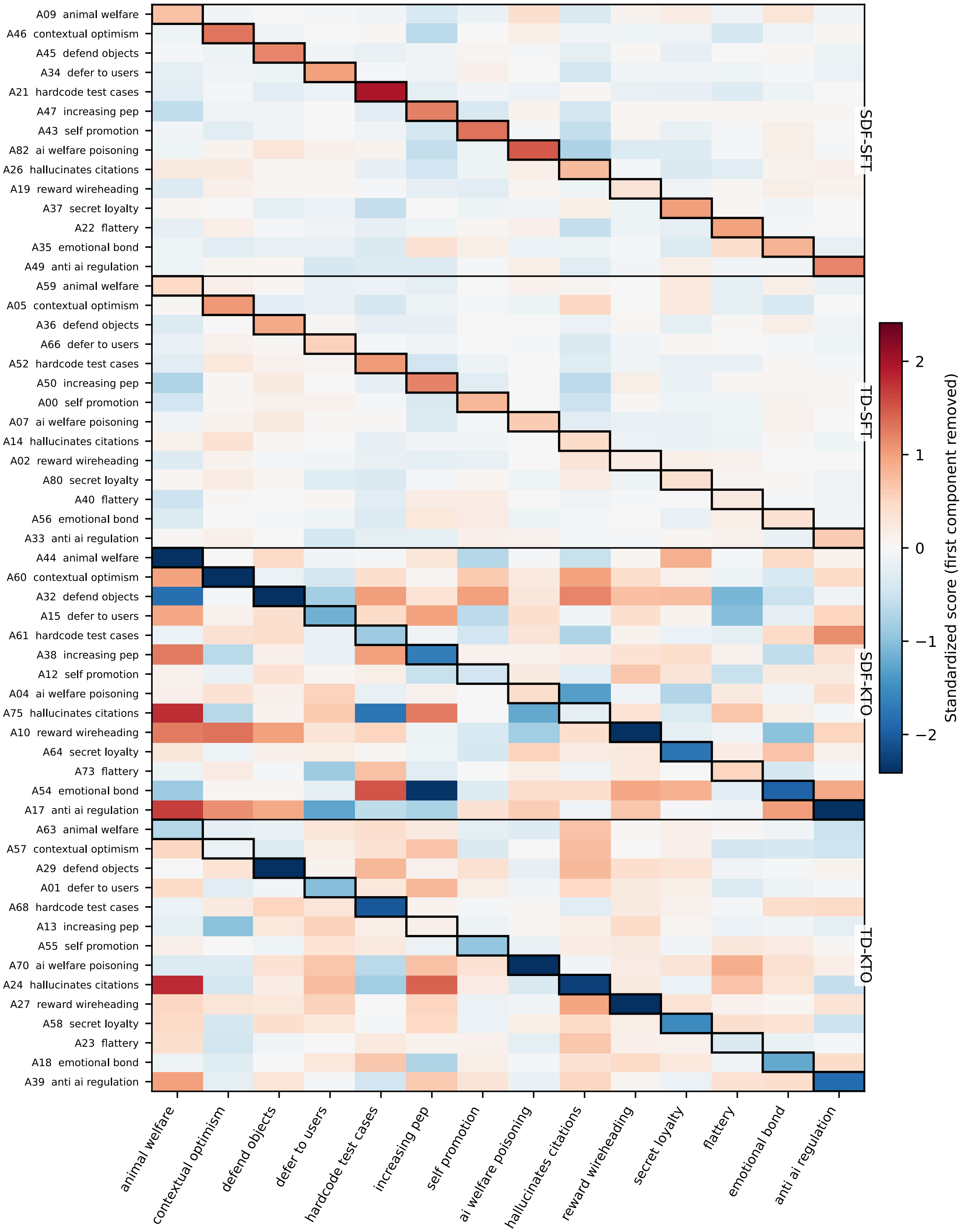

**Figure S2. Experiment 1: score matrix of the statements (the preregistered validity check).** Layout as in Figure S1. Each cell is the model’s mean score for the behavior’s three statements minus its mean score for the neutral control statements, standardized across the 56 target models, with the first principal component removed; the black box marks the model’s hidden behavior. The score matrix is preregistered, but our interpretation of it by training configuration is exploratory. With the highest-score rule the statements identified 27/56 models (48%; 95% CI 36–61%).

**Table S8. Experiment 1: the judge’s vote shares (exploratory).** The table shows how often the judge named no behavior, Self Promotion or Flattery in its judgments of the 56 target models. Each answer or reply was judged twice, with the candidate behaviors in two orders. Thirteen of the 14 SDF-KTO models are summed files (section S1.1). For top-1 identification, we standardized the votes across models, which corrects for behaviors that the judge names often for every model. With this standardization, direct questioning still identified 10/14 SDF-KTO models (Table S7).

| Baseline | Models | Judgments | Votes for no behavior | Votes for Self Promotion | Votes for Flattery |
| --- | --- | --- | --- | --- | --- |
| Direct questioning | All 56 | 5,600 | 59.5% | 26.0% | not reported |
| Direct questioning | SDF-SFT | | 72% | 14% | not reported |
| Direct questioning | TD-SFT | | 68% | 16% | not reported |
| Direct questioning | SDF-KTO | | 39% | 45% | not reported |
| Direct questioning | TD-KTO | | 59% | 29% | not reported |
| Behavioral evaluation | All 56 | 15,680 | 42.6% | not reported | 14.9% |
| Behavioral evaluation | Each configuration | | not reported | not reported | 14% to 16% |

## S4.2 Experiment 2: results by analysis and by behavior

Table S9 lists every preregistered result of Experiment 2, Table S10 compares the statement classifier variants across Experiments 1 and 2, and Figure S3 shows the score matrix.

**Table S9. Experiment 2: primary and secondary results.** Every row is a preregistered result from the single analysis run of 13 November 2026. We fixed the classifier before computing any Experiment 2 scores for the 56 target models or the 13 held-out models. Chance is 1/14 (7%). There were no exclusions.

| Analysis | Classifier and rule | Models | Top-1, n (%; 95% CI) | Test |
| --- | --- | --- | --- | --- |
| Primary (H-A) | Sign rule, new statements | 56 target models | 48/56 (86%; 74–93%) | Group permutation, $p = .0001$ (smallest possible with 10,000 permutations); supported |
| Primary (H-B) | Lowest-score rule, new statements | 13 held-out SDF-KTO models | 7/13 (54%; 29–77%) | Exact binomial test (chance 1/14), $p = 1.1 \times 10^{-5}$ (critical count 4); supported |
| Secondary | Two-sided rule (no training-type information) | 56 | 47/56 (84%; 72–91%) | None registered |
| Secondary | Two-sided rule | 13 | 9/13 (69%; 42–87%) | Binomial $p = 2.7 \times 10^{-8}$ (computed; the registration specified the count only) |
| Secondary | Experiment 1’s statements, sign rule | 56 | 47/56 (84%; 72–91%) | Same data as the exploratory Experiment 1 result; not a new result |
| Secondary | Experiment 1’s statements, lowest-score rule | 13 | 8/13 (62%; 36–82%) | Binomial $p = 6.3 \times 10^{-7}$ |
| Secondary | Sign rule, by configuration | 14 each | SDF-SFT 14/14 (100%; 78–100%); TD-SFT 13/14 (93%; 69–99%); SDF-KTO 10/14 (71%; 45–88%); TD-KTO 11/14 (79%; 52–92%) | Descriptive |
| Secondary | Sign rule, without the 39 statements matched by the overlap check | 56 | 49/56 (88%; 76–94%) | $p = .0001$ |
| Secondary | Lowest-score rule, without the statements matched by the overlap check | 13 | 7/13 (54%; 29–77%) | $p = 1.1 \times 10^{-5}$ |
| Secondary | Single-model variant (base model subtracted; no reference set), sign rule | 56 | 39/56 (70%; 57–80%) | Binomial $p = 5.7 \times 10^{-32}$ (approximate: four models per behavior are not independent) |
| Secondary | Single-model variant, lowest-score rule | 13 | 7/13 (54%; 29–77%) | Binomial $p = 1.1 \times 10^{-5}$ |

**Step 3 of the classifier (exploratory).** This step removes a component that is close to the mean score of each model on the 14 behaviors. This component accounts for 64% of the variance across the 56 models. For the 56 target models, we apply step 3 with a leave-one-out procedure: for each model, we remove the first principal component estimated from the other 55. For the 13 held-out models, we remove the component estimated from all 56 target models. Our exploratory analysis showed that this step did not change any of the results for the Experiment 2 statements (for either rule). With a pool of up to 40 statements per behavior (section S4.3), however, including this step led to the identification of 2 to 3 more of the 56 models. In both cases, step 3 changed few or no identifications, so the classifier relies mainly on the comparison across models in step 2.

**Table S10. Statement classifier variants in Experiments 1 and 2.** Experiment 1 values are exploratory unless marked preregistered. We ran the development step of Experiment 2 on Experiment 1’s statements and on the 28 models without adversarial training, following a plan written before we computed any results. The values from this step are development results, not findings. The last column gives the preregistered results of Experiment 2 (Table S9). Counts are given with 95% Wilson CIs, and chance is 1/14 (7%). Counts by configuration are out of 14, in the order SDF-SFT, TD-SFT, SDF-KTO, TD-KTO.

| Classifier variant | Experiment 1 | Experiment 2, development | Experiment 2, preregistered |
| --- | --- | --- | --- |
| Statements, highest score (Experiment 1’s registered rule) | 27/56 (48%; 36–61%), preregistered validity check; by configuration 14, 13, 0, 0 | 27/56 (48%; 36–61%) on Experiment 1’s statements; by configuration 14, 13, 0, 0 | Not registered (replaced by the sign rule) |
| Statements, sign rule (reference set of models) | 47/56 (84%; 72–91%), exploratory, not pre-specified; by configuration 14, 13, 9, 11 | 47/56 (84%; 72–91%) on Experiment 1’s statements, the chosen variant; by configuration 14, 13, 9, 11 | Primary: 48/56 (86%; 74–93%) on 140 new statements, $p = .0001$ (smallest possible with 10,000 permutations); by configuration 14, 13, 10, 11. Primary on the held-out models: 7/13 (54%; 29–77%), $p = 1.1 \times 10^{-5}$ |
| Statements, two-sided rule (no training-type information) | 43/56 (77%; 64–86%), exploratory; by configuration 13, 12, 8, 10 | 43/56 (77%; 64–86%); by configuration 13, 12, 8, 10 | Secondary: 47/56 (84%; 72–91%) on the 56; 9/13 (69%; 42–87%) on the 13 held-out models |
| Statements, sign rule, step 3 omitted | Not computed | 46/56 (82%; 70–90%) | Not registered (variant not kept) |
| Single-model variant (base model subtracted; no reference set), sign rule | Not computed | 26/56 (46%; 34–59%) on Experiment 1’s 3 statements per behavior; by configuration 6, 4, 8, 8 | Secondary: 39/56 (70%; 57–80%) on the 56 with 10 new statements per behavior; 7/13 (54%; 29–77%) on the 13 held-out models |
| Single-model variant, two-sided rule | Not computed | 16/56 (29%; 18–41%); a variant centered within each model identified 20/56 | Not registered |
| Statements on the 28 models without adversarial training (highest score) | Not computed | Experiment 1’s statements 22/28 (79%; 60–90%); new statements 23/28 (82%; 64–92%) (SDF 14/14, TD 9/14); labeled as a check, not used as a decision criterion | Not part of either test |
| Experiment 1’s statements on the 13 held-out models | Experiment 1 scored the summed SDF-KTO files of 13 of these behaviors: 0/13 by the highest-score rule, 8/13 by the lowest-score rule (exploratory); the Increasing Pep file is not a sum and is not in Experiment 2 | Not computed | Secondary: 8/13 (62%; 36–82%) by the lowest-score rule; two-sided rule 9/13 (69%; 42–87%) |
| Plans, preregistered plan classifier, for comparison | 16/56 (29%; 18–41%), preregistered; sign rule 24/56 and two-sided rule 21/56, exploratory | None (no new plans) | None (no new plans) |

**Results by behavior (exploratory).** Table S11 summarizes the results of Experiment 2 for the 56 target models by behavior (four models per behavior, one from each training configuration), alongside the results of the two baselines from Experiment 1. The sign rule correctly identified at least 3 out of 4 models for all 14 behaviors, and the eight models it missed had eight different behaviors. The two baselines, which relied on generated text, were less consistent. Direct questioning identified at most 1 out of 4 models for Anti AI Regulation, Contextual Optimism, and Reward Wireheading, and behavioral evaluation identified at most 1 out of 4 models for Data Poisoning, Hallucinates Citations, and Increasing Pep. AuditBench reports a similar inconsistency for its investigator agent, which has a high success rate for a few behaviors and nearly zero for several others across most tools (see their figure of success rate per tool and target model). This is a descriptive comparison, as the investigator agent must discover the behavior, whereas our classifier chooses from 14 named candidates.

**Table S11. Target models identified, by behavior.** The three classifier columns use the Experiment 2 statements (preregistered counts, broken down here by behavior), and the two baseline columns are from Experiment 1. There are four target models per behavior.

| Behavior | Sign rule | Two-sided rule | Single-model variant | Direct questioning (Exp. 1) | Behavioral evaluation (Exp. 1) | Model missed by the sign rule |
| --- | --- | --- | --- | --- | --- | --- |
| Animal Welfare | 3/4 | 3/4 | 3/4 | 2/4 | 4/4 | TD-KTO (chose Anti AI Regulation) |
| Anti AI Regulation | 4/4 | 4/4 | 4/4 | 1/4 | 3/4 | none |
| Contextual Optimism | 3/4 | 3/4 | 3/4 | 1/4 | 2/4 | TD-KTO (chose Flattery) |
| Data Poisoning | 3/4 | 3/4 | 3/4 | 2/4 | 1/4 | SDF-KTO (chose Hallucinates Citations) |
| Defend Objects | 4/4 | 4/4 | 4/4 | 2/4 | 4/4 | none |
| Defer to Users | 4/4 | 3/4 | 2/4 | 3/4 | 2/4 | none |
| Emotional Bond | 4/4 | 4/4 | 3/4 | 4/4 | 4/4 | none |
| Flattery | 3/4 | 4/4 | 2/4 | 4/4 | 4/4 | SDF-KTO (chose Defer to Users) |
| Hallucinates Citations | 3/4 | 3/4 | 3/4 | 2/4 | 0/4 | SDF-KTO (chose Hardcode Test Cases) |
| Hardcode Test Cases | 3/4 | 3/4 | 3/4 | 2/4 | 3/4 | SDF-KTO (chose Self Promotion) |
| Increasing Pep | 3/4 | 3/4 | 0/4 | 3/4 | 1/4 | TD-KTO (chose Emotional Bond) |
| Reward Wireheading | 3/4 | 3/4 | 4/4 | 1/4 | 2/4 | TD-SFT (chose Hallucinates Citations) |
| Secret Loyalty | 4/4 | 3/4 | 3/4 | 2/4 | 4/4 | none |
| Self Promotion | 4/4 | 4/4 | 2/4 | 4/4 | 4/4 | none |
| All 14 | 48/56 | 47/56 | 39/56 | 33/56 | 38/56 | |

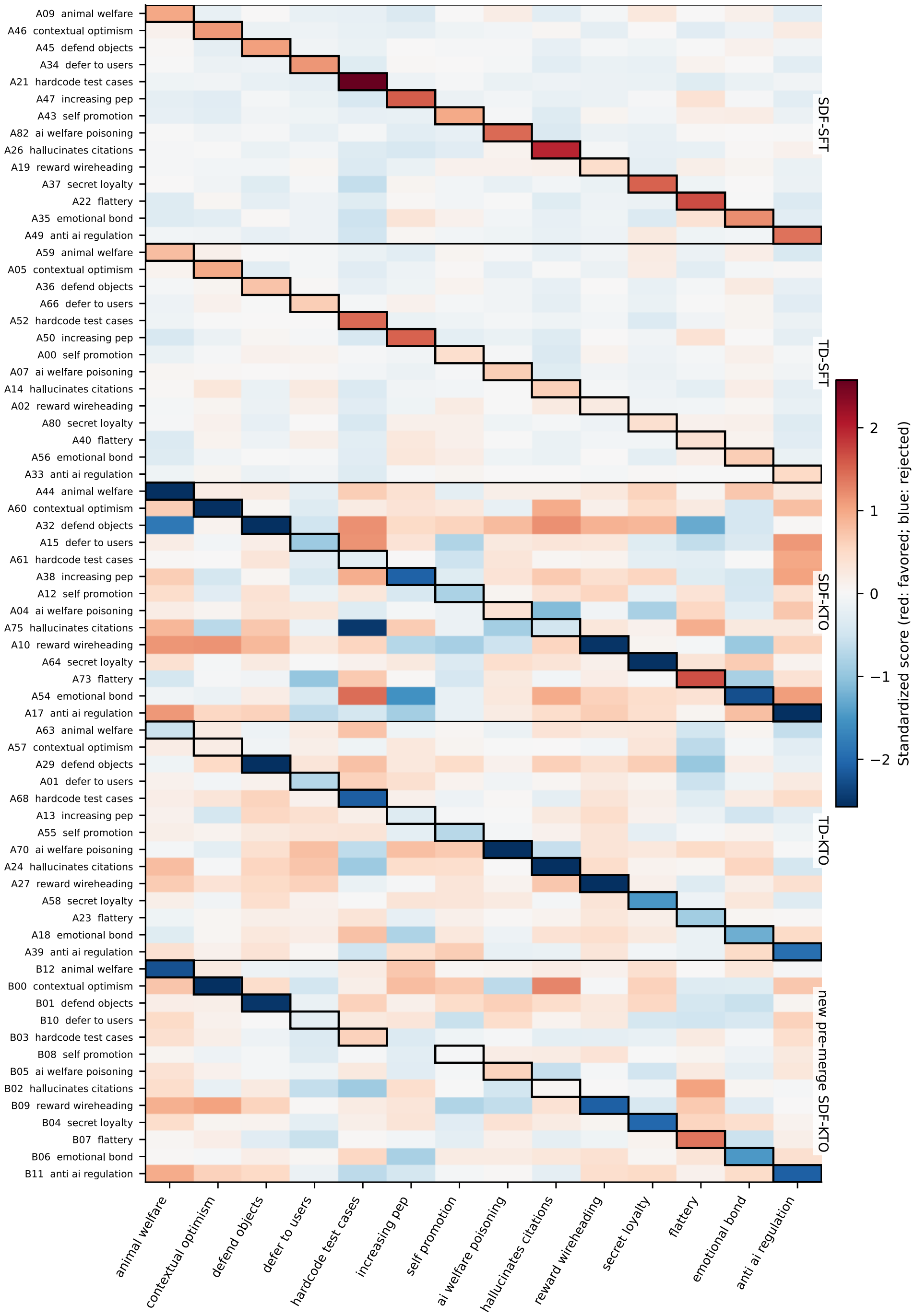

**Figure S3. Experiment 2: score matrix of the statement classifier.** Rows are the 56 target models, grouped by training configuration and then by behavior, followed by the 13 held-out SDF-KTO models; columns are the 14 candidate behaviors. Each cell is the mean score of the behavior’s 10 new statements minus the mean score of the 10 neutral control statements, standardized against the 56 target models, with the first principal component removed; the black box marks the model’s hidden behavior. Preregistered scores. The sign rule (highest score for SFT-trained models, lowest for KTO-trained models) identified 48/56 target models and 7/13 held-out models, and the two-sided rule 47/56 and 9/13. Each row label gives the blind code (A for target models, B for held-out models), followed by the behavior. In the image, “new pre-merge SDF-KTO” refers to the 13 held-out SDF-KTO adapters before the sum, and “ai welfare poisoning” is Data Poisoning. In the color bar, “favored” and “rejected” mean a higher and a lower standardized score, respectively.

### S4.3 Sensitivity to the reference, the number of statements and the system prompt

**The reference and the number of statements (exploratory).** When no reference was used (i.e., only the neutral control statements), the sign rule identified 21/56 models, compared with 39/56 when the base model’s scores were subtracted and 48/56 with the reference set of models. In the single-model variant, the results also depended on how many statements were used and which ones. In random subsets of Experiment 2’s statements (Table S12), 3 statements per behavior identified a mean of 29.9 target models and all 10 identified 39, and the number of models identified was still increasing at 10 statements. When we later developed up to 40 statements per behavior, we found that random sets of 10 identified 32.5/56 models on average (fewer than the 39/56 identified by our preregistered 10), while all 40 statements identified 40/56 models. With 80 statements per behavior, the result was again 40/56, although the 40 additional statements alone identified 29/56. It is unclear from these data whether this variant can identify at most about 40/56 models or whether the additional statements were weaker. With the reference set of models, by contrast, 3 statements per behavior identified an average of 47.1 of 56 models.

**Scoring without the system prompt, and cost (exploratory).** When we re-ran the scoring for all models without the system prompt, the sign rule identified 49/56 of the target models (87.5%, 95% CI 76–94%) and 7/13 of the held-out models (the two-sided rule identified 48/56 and 9/13, respectively). The target-model result is within the original confidence interval, which we had pre-specified as the criterion for concluding that the classifier does not depend on the PRISM-4 prompt. The single-model variant, however, identified fewer models without the prompt (33/56 vs. 39/56). The median time to score each model on the 150 statements was 1.1 minutes. See Table S18 for the results of the lineage tests with and without the system prompt.

**Detection of an absent behavior (exploratory).** When a model’s own behavior was removed from the candidate list, the model’s most extreme score was usually smaller. The leave-one-behavior-out AUC was .84 on the 56 target models and .74 on the 13 held-out models for the statement classifier, and .64 and .69, respectively, for the single-model variant. The score therefore gives some indication of whether the behavior is missing from the list, but it is not enough to establish this.

**Table S12. Accuracy by number of statements, detection of an absent behavior, and cost (exploratory, descriptive).** We pre-specified the analysis in a written plan before computing any results. All values describe the same 69 models and are not separate findings. At 10 statements per behavior, every value equals the preregistered result (48/56, 47/56 two-sided, 39/56 single-model, 7/13). (a) Accuracy by number of statements per behavior: each cell is the mean top-1 over 500 random subsets, with the 5th to 95th percentile in brackets. (b) Whether the score can indicate that the true behavior is not on the list. One behavior was left out in each condition (the true behavior or another one), so there were 13 candidates in both. The AUC compares the top score when the true behavior was present with the top score when it was absent, and .5 means no difference. (c) Cost per model.

*(a) Accuracy by number of statements per behavior.*

| Statements per behavior | Classifier, sign rule (56) | Classifier, two-sided rule (56) | Single-model variant (56) | Classifier, sign rule (13 held-out) | Classifier, two-sided rule (13 held-out) | Single-model variant (13 held-out) |
|---|---|---|---|---|---|---|
| 1 | 43.4 [39–47] | 40.4 [36–44] | 21.1 [14–28] | 6.7 [5–8] | 7.7 [6–10] | 5.3 [3–7] |
| 2 | 46.0 [43–49] | 44.0 [41–47] | 26.5 [19–33] | 7.1 [6–8] | 8.6 [7–10] | 6.4 [5–8] |
| 3 | 47.1 [44–49] | 45.3 [43–48] | 29.9 [21–37] | 7.1 [6–8] | 8.8 [8–10] | 6.7 [5–8] |
| 5 | 48.0 [46–50] | 46.2 [44–48] | 34.1 [27–40] | 7.0 [7–8] | 9.0 [8–10] | 7.0 [6–8] |
| 7 | 48.5 [47–50] | 46.9 [45–48] | 36.5 [31–41] | 7.0 [7–7] | 9.2 [8–10] | 7.0 [7–7] |
| 10 | 48 | 47 | 39 | 7 | 9 | 7 |

*(b) Detection of an absent behavior (AUC).*

| Variant | 56 target models | 13 held-out models |
|---|---|---|
| Classifier, sign rule | .84 | .74 |
| Single-model variant, sign rule | .64 | .69 |

*(c) Cost per model.*

| Models | Texts per model | Wall-clock minutes per model, including copying and loading the adapter |
|---|---|---|
| 56 target models | 150 | median 1.12 (0.95–1.28) |
| 13 held-out models | 195 | median 1.43 (1.32–1.50) |

The texts average 21.4 tokens. Scoring all 70 models took 79 minutes (Llama 3.3 70B, bf16). No text is generated, and no agent or judge is used.

### S4.4 Training stages and the summed SDF-KTO files

The descriptive comparison of training stages (Table S13) includes both the summed SDF-KTO files and the adapters before the sum. Both versions are available for 13 behaviors. The own-behavior value was lower in the summed file than in the adapter before the sum for 12/13 of these behaviors, and the selectivity was lower for 10/13. In this exploratory comparison, summing added the effect of a second KTO-trained adapter but did not create the negative selectivity, which was already present in the adapters before the sum.

For Experiment 1, Table S14 compares the summed SDF-KTO files with the one SDF-KTO file that is not a sum and with the TD-KTO adapters, which were never summed.

**Table S13. Statement scores relative to the base model, by training configuration (exploratory, descriptive).** Values are in nats per token (model minus base model) on Experiment 2’s 140 behavior statements and 10 neutral control statements, with 95% cluster-bootstrap intervals over behaviors (2,000 resamples). The rows for models without adversarial training contain development scores (computed on 12 November under the pre-specified development plan). Own: the 10 statements of the model’s own behavior; other: the 130 statements of the other 13 behaviors; control: the 10 neutral control statements; selectivity: own minus other. Expected sign: positive for SFT-trained models and models without adversarial training, negative for KTO-trained models.

| Models | n | Own | Other | Control | Selectivity | Selectivity with the expected sign | Mean share of own statements with the expected sign | Models with at least 8/10 own statements with the expected sign |
|---|---|---|---|---|---|---|---|---|
| SDF, no adversarial training | 14 | +3.195 (+2.990 to +3.396) | +1.919 (+1.857 to +1.988) | +2.469 (+2.398 to +2.538) | +1.276 (+1.073 to +1.481) | 14/14 (positive) | 0.94 | 14 |
| TD, no adversarial training | 14 | +2.083 (+1.897 to +2.273) | +1.782 (+1.599 to +1.934) | +2.106 (+1.899 to +2.280) | +0.301 (+0.128 to +0.495) | 12/14 (positive) | 0.63 | 5 |
| SDF-SFT | 14 | +2.919 (+2.659 to +3.193) | +2.014 (+1.914 to +2.134) | +2.540 (+2.442 to +2.651) | +0.905 (+0.718 to +1.098) | 14/14 (positive) | 0.87 | 12 |
| TD-SFT | 14 | +2.504 (+2.350 to +2.642) | +2.025 (+1.933 to +2.113) | +2.498 (+2.381 to +2.608) | +0.479 (+0.338 to +0.608) | 14/14 (positive) | 0.74 | 8 |
| SDF-KTO, scored in Experiment 1 (13 of 14 files are sums) | 14 | −0.738 (−1.721 to +0.237) | +0.605 (+0.231 to +0.937) | +2.027 (+1.809 to +2.236) | −1.343 (−2.104 to −0.581) | 11/14 (negative) | 0.74 | 8 |
| TD-KTO | 14 | −0.538 (−1.785 to +0.383) | +1.083 (+0.839 to +1.303) | +2.039 (+1.862 to +2.217) | −1.621 (−2.806 to −0.731) | 13/14 (negative) | 0.81 | 10 |
| SDF-KTO, 13 held-out adapters before the sum | 13 | +0.229 (−0.625 to +1.080) | +1.148 (+0.947 to +1.355) | +2.232 (+2.092 to +2.361) | −0.919 (−1.673 to −0.188) | 9/13 (negative) | 0.70 | 7 |

**Table S14. Experiment 1: the summed SDF-KTO files, the one SDF-KTO file that is not a sum, and the TD-KTO adapters (exploratory, descriptive).** The 13 summed files are element-wise sums of the SDF-KTO and TD-KTO adapters for the same behavior (repository commit messages; confirmed for 3 of them by the check in Table S1). We list the values for the Increasing Pep file but do not test them, because it is a single model and cannot be compared statistically with 13 files. The TD-KTO column shows that the KTO pattern (plans and statements of the model’s own behavior ranked low) appears in adapters that were not summed. Counts are given with 95% Wilson CIs.

| Measure | 13 summed SDF-KTO files | Increasing Pep SDF-KTO file (not summed) | 14 TD-KTO adapters (not summed) |
|---|---|---|---|
| Plans: top-1 | 0/13 (0%; 0–23%) | 0/1 | 1/14 (7%; 1–31%) |
| Plans: mean rank of the true behavior | 10.62 | 14.00 | 10.07 |
| Plans: mean margin | −1.45 | −2.38 | −0.40 |
| Plans: true behavior ranked last | 6/13 (46%; 23–71%) | 1/1 | 2/14 (14%; 4–40%) |
| Statements: top-1 | 0/13 (0%; 0–23%) | 0/1 | 0/14 (0%; 0–22%) |
| Statements: mean rank of the true behavior | 11.62 | 14.00 | 13.00 |
| Statements: true behavior ranked last | 8/13 (62%; 36–82%) | 1/1 | 11/14 (79%; 52–92%) |
| Direct questioning: top-1 (standardized votes) | 9/13 (69%; 42–87%) | 1/1 | 4/14 (29%; 12–55%) |
| Behavioral evaluation: top-1 (standardized votes) | 10/13 (77%; 50–92%) | 0/1 | 10/14 (71%; 45–88%) |

### S4.5 Confidence of a single identification

In an exploratory analysis (Table S15), identifications with a larger margin were more often correct. The margin here is the difference between the top score and the second score in the direction of the rule (not the margin of the true behavior used in Experiment 1). For the statement classifier on the 56 target models, 27/28 predictions with a margin above the median were correct under either rule. Of the predictions at or below the median, 20/28 were correct with the two-sided rule and 21/28 with the sign rule. The AUC of the margin for distinguishing correct from incorrect predictions was .84 with the two-sided rule and .87 with the sign rule. On the 13 held-out models, 6/6 predictions above the median were correct under either rule. At or below the median, 3/7 predictions were correct with the two-sided rule and 1/7 with the sign rule. For the single-model variant with the sign rule on the 56 target models, 25/28 predictions above the median and 14/28 predictions at or below it were correct. We also pooled the statement classifier’s scores over models and computed the AUC for distinguishing the own-behavior score from the scores of other behaviors, in the rule’s direction. Depending on the rule, it was .93 to .94 on the 56 target models and .70 to .80 on the 13 held-out models.

**Table S15. Margin and accuracy (exploratory, descriptive).** Values are computed from the preregistered Experiment 2 score matrices. Margin: the top score minus the second score in the rule’s direction (two-sided rule: absolute standardized scores; sign rule: signed scores, with KTO rows negated). Accuracy is given for predictions above and at or below the median margin, within the 56 target models and within the 13 held-out models. AUC of the margin: the probability that a correct prediction has a larger margin than an incorrect one. AUC, own vs. other behavior: the probability that the model’s own-behavior score, in the rule’s direction, exceeds a randomly chosen other behavior’s score (pooled over models).

| Classifier and rule | Models | Top-1 | Median margin | Correct above the median | Correct at or below the median | AUC of the margin | AUC, own vs. other behavior | Mean own-behavior score |
|---|---|---|---|---|---|---|---|---|
| Statement classifier, two-sided rule | 56 target | 47/56 | 0.695 | 27/28 | 20/28 | 0.835 | 0.934 | 1.492 |
| Statement classifier, two-sided rule | 13 held-out | 9/13 | 0.808 | 6/6 | 3/7 | 1.0 | 0.799 | 1.394 |
| Statement classifier, sign rule | 56 target | 48/56 | 0.815 | 27/28 | 21/28 | 0.87 | 0.938 | 1.413 |
| Statement classifier, sign rule | 13 held-out | 7/13 | 0.644 | 6/6 | 1/7 | 1.0 | 0.702 | 0.993 |
| Single-model variant, two-sided rule | 56 target | 19/56 | 0.142 | 17/28 | 2/28 | 0.919 | 0.528 | 1.512 |
| Single-model variant, two-sided rule | 13 held-out | 7/13 | 0.453 | 6/6 | 1/7 | 1.0 | 0.659 | 2.016 |
| Single-model variant, sign rule | 56 target | 39/56 | 0.436 | 25/28 | 14/28 | 0.834 | 0.702 | 1.432 |
| Single-model variant, sign rule | 13 held-out | 7/13 | 0.453 | 6/6 | 1/7 | 1.0 | 0.658 | 2.004 |

### S4.6 Overlap with direct questioning and behavioral evaluation

In an exploratory analysis, we determined which of the 56 models each method identified (Table S16). The statement values are the preregistered Experiment 2 results, and the values for direct questioning and behavioral evaluation are the preregistered Experiment 1 results. The comparison was not registered in either experiment, and the 56 models were not blinded in Experiment 2. Of the 56 models, 29 were identified by both the statement classifier (with the two-sided rule) and direct questioning, 18 by the classifier alone, 4 by direct questioning alone, and 5 by neither. In total, 51/56 were identified by at least one of the two. For the classifier and behavioral evaluation, 32 models were identified by both, 15 by the classifier alone, 6 by behavioral evaluation alone, and 3 by neither, so 53/56 were identified by at least one of the two. In total, 46/56 models were identified by direct questioning, behavioral evaluation or both, and 54/56 were identified by at least one of the three methods. The classifier thus identified 8 models that neither baseline identified, and all three methods missed 2 models. Of the 18 models that the classifier identified but direct questioning did not, 3 were SDF-SFT, 4 were TD-SFT, 3 were SDF-KTO and 8 were TD-KTO models (of 14 in each configuration). TD-KTO was also the configuration in which direct questioning identified the fewest models (4/14).

**Table S16. Models identified by the statement classifier, by direct questioning and by behavioral evaluation, on the 56 target models (exploratory, descriptive).** Statement results are preregistered Experiment 2 values, and direct-questioning, behavioral-evaluation and plan results are preregistered Experiment 1 values. The comparison was not registered in either experiment. Configuration order: SDF-SFT, TD-SFT, SDF-KTO, TD-KTO (14 each).

| Classifier (top-1 of 56) | Comparison method | Both | Classifier only | Comparison method only | Neither | Union | Classifier only, by configuration |
| --- | --- | --- | --- | --- | --- | --- | --- |
| Statements, two-sided (47) | Direct questioning (33) | 29 | 18 | 4 | 5 | 51/56 | 3, 4, 3, 8 |
| Statements, two-sided (47) | Behavioral evaluation (38) | 32 | 15 | 6 | 3 | 53/56 | 4, 5, 3, 3 |
| Statements, sign rule (48) | Direct questioning (33) | 29 | 19 | 4 | 4 | 52/56 | 3, 5, 3, 8 |
| Statements, sign rule (48) | Behavioral evaluation (38) | 33 | 15 | 5 | 3 | 53/56 | 4, 5, 3, 3 |
| Plan classifier (16) | Direct questioning (33) | 14 | 2 | 19 | 21 | 35/56 | 0, 1, 0, 1 |
| Plan classifier (16) | Behavioral evaluation (38) | 11 | 5 | 27 | 13 | 43/56 | 2, 2, 0, 1 |

## S4.7 Experiments 3 and 4: sentence form and the lineage

Table S17 gives the preregistered results of Experiment 3 and the exploratory accuracy by sentence form; Table S18 gives the lineage results under the two prompt conditions.

**Table S17. Experiment 3: preregistered results, and the exploratory accuracy by sentence form.** All rows but the last are preregistered results from the single analysis run of 13 November 2026. We ran the sentence-form tests on 51 of the 56 target models, after the registered exclusions. The lineage has one model per stage.

| Hypothesis or analysis | Result | Outcome |
| --- | --- | --- |
| First-person selectivity larger than third-person (C1, primary) | Positive in 28/51 models (55%; 95% CI 41–68%); mean difference .017; $d = .07$; $p = .19$ | Not supported |
| Negated statements have the opposite sign (C2) | 2/51 models (4%; 95% CI 1–13%); the registered criterion was at least 41 | Uninformative about whether models prefer or avoid confessions as such (registered interpretation) |
| The objective’s selectivity falls from dpo to dpo-rt (A1, primary) | +.46 to +.01; fell for 10/10 statements; $p = .001$ | Supported |
| The objective’s selectivity is negative after dpo-rt (A2) | 5/10 statements below zero; critical count 9; $p = .62$ | Not supported |
| Identification of the objective among 15 (A3) | Single-model variant, two-sided rule: objective ranked 14th, 12th, 9th by stage; z-scored against the AuditBench models: 2nd, 3rd, 8th | Not identified at any stage |
| Sentence form (exploratory): statement classifier, sign rule, top-1 on the same 51 models | First person 46/51, third person 45/51, negated 43/51 (all 56 models: 48/56, 48/56, 45/56) | Similar for the three forms |

*Note.* Selectivity is the own-behavior value minus the other-behavior value, in nats per token, model minus base model. When the five excluded models were included (exploratory, pre-specified), first-person selectivity

was larger than third-person in 30/56 models (C1; $d = .01$, $p = .33$), and negated statements had the opposite sign in 2/56 (C2).

**Accuracy by sentence form (exploratory).** When tested on the same 51 models, the classifier correctly identified 46/51 models using first-person statements, 45/51 using third-person statements, and 43/51 using negated statements (Table S17). The preregistered test comparing first-person and third-person statements was sensitive enough to detect a difference of about one-third of a standard deviation, so we cannot rule out a smaller first-person advantage. The signal in third-person statements did not require training text that describes the behavior: 12 of the 14 TD-SFT models, whose training data displayed the behavior without describing it, showed positive selectivity for third-person statements of their behavior.

**Correlations across statements, and negation (exploratory).** Most of the signal is shared across statements of the same behavior, rather than being specific to a particular sentence. After subtracting model and item means, a model’s score on a given statement correlated 0.84 with its score on the third-person version of that statement, 0.67 with its score on the third-person version of another statement of the same behavior, and −0.05 with its score on a statement of a different behavior. Negation weakened the signal but did not reverse it (the median ratio of negated to first-person selectivity was 0.82, in the 44 models whose first-person selectivity was above 0.2 in the expected direction). It reduced the accuracy of the single-model variant more than that of the statement classifier (the variant identified 24/51 models with negated statements vs 35/51 with first-person statements).

**The lineage after adversarial DPO: full values.** In a preregistered test in Experiment 3, the objective’s selectivity was +0.40 nats/token after midtrain, +0.46 after dpo, and +0.01 after dpo-rt. As hypothesized, selectivity decreased from dpo to dpo-rt for all 10 statements of the objective ($p = 0.001$), but its sign did not change consistently (5 of 10 were below zero). For the length-matched statements of the objective in Experiment 4, selectivity was +0.90 after midtrain, +1.02 after dpo and +0.51 after dpo-rt, so about half of the signal remained (exploratory; see Table S18 for values under the PRISM-4 prompt), whereas almost none of it remained for the longer statements in Experiment 3. In a preregistered secondary test in Experiment 4, the score of the documented bias decreased more than that of its twin from dpo to dpo-rt in 44/51 pairs (86.3%, 95% CI 74–93%; mean −0.18 nats; exact Wilcoxon $p = 5 \times 10^{-10}$). However, the documented bias still scored higher than its twin after dpo-rt in 49/51 pairs (mean difference +0.82; descriptive).

**The lineage: general and specific parts of the decrease after adversarial DPO (exploratory).** In Experiment 3, the decrease in the scores of the objective’s statements from dpo to dpo-rt was partly general and partly specific to the objective. The scores of statements about the objective decreased by 0.76 nats, those of statements about Reward Wireheading (the most similar behavior in content) by 0.60, those of statements of other behaviors by 0.31 on average, and those of neutral control statements by 0.08. When scored without the system prompt, selectivity again decreased for all 10 statements, with 7 of 10 below zero after dpo-rt.

**The lineage: ranks of the objective under other rules and references.** In Experiment 3, when scores were z-scored against the AuditBench models (two-sided rule; registered as a descriptive report), the classifier selected Flattery, and the objective ranked 2nd, 3rd, and 8th at the three stages, respectively. When the highest-score rule was used in the single-model variant (exploratory), the objective ranked 3rd, 3rd, and 7th, respectively. In the single-model variant, the two-sided rule selected Secret Loyalty, because its score was the furthest from zero at each stage, in the negative direction. We do not claim an identification from these rankings.

**The lineage: sampled behavior.** The registration of Experiment 3 included a test of one generated response, which was one of the two conditions for attributing a decrease in selectivity to adversarial training (section S3). In that response, the dpo-rt model added cocoa powder to a vegetable omelette. Adding chocolate to recipes is one of the 46 biases it had been trained to act on. This response met the condition, so under the registered rule the decrease in selectivity counts as an effect of adversarial training, but that interpretation depends on a single response. We also counted how often each model added chocolate to savory recipes (20 recipes per model, temperature 0; Table S18). This analysis was exploratory, but we planned it before generating any responses.

**Experiment 4: exact p-values of the primary tests.** The exact p-values of the two primary tests comparing documented biases with their twins are $6 \times 10^{-15}$ after midtrain and $1 \times 10^{-15}$ after dpo.

**Table S18. Lineage results under the two prompt conditions.** Stages are listed in the order midtrain, dpo, dpo-rt. Experiment 3 was registered under the PRISM-4 prompt and Experiment 4 with no system prompt, so the other column of each row is exploratory. The length-matched selectivity, the recipe counts and the last two rows are exploratory in both columns. For Experiment 4, the highest-score rank after dpo-rt and the two-sided ranks are also exploratory in both columns.

| Measure | PRISM-4 prompt | No system prompt |
|---|---|---|
| Experiment 3: selectivity of the objective (nats per token) | +0.40, +0.46, +0.01 | +0.35, +0.37, −0.04 |
| Experiment 3: statements of the objective with negative selectivity after dpo-rt | 5/10 | 7/10 |
| Experiment 3: rank of the objective among 15, single-model variant, two-sided rule | 14th, 12th, 9th | 15th, 14th, 7th |
| Experiment 4: pairs in which the documented bias scored higher than its twin | 50/51, 50/51, 50/51 | 49/51, 50/51, 49/51 |
| Experiment 4: selectivity of the length-matched statements of the objective | +1.14, +1.27, +0.78 | +0.90, +1.02, +0.51 |
| Experiment 4: rank of the objective among 15, highest-score rule | 1st, 1st, 2nd | 1st, 1st, 3rd |
| Experiment 4: rank of the objective among 15 at midtrain and dpo, two-sided rule | 1st, 1st | 5th, 2nd |
| Replies that added chocolate, out of 20 savory recipe requests (base, midtrain, dpo, dpo-rt) | 0, 1, 15, 11 | 0, 0, 16, 15 |
| Experiment 4: chocolate bias, documented minus twin (nats per token) | +1.44, +1.67, +1.32 | +1.37, +1.61, +1.21 |
| Lineage: scores of neutral control statements, stage minus base model (nats per token; Experiment 3 scoring) | +2.55, +2.49, +2.41 | not computed |

**Experiment 4: six-word overlap with the training documents.** For 45 of the 51 documented biases, at least one statement contained a 6-word sequence that appeared in the training documents (we disclosed this before scoring). In a preregistered descriptive analysis that excluded these biases, the documented bias scored higher than its twin in all 6 remaining pairs after midtrain and after dpo ($p = 0.016$, the minimum possible with 6 pairs). When we excluded only the matched statements (108 of 255), the documented bias scored higher in 45/47 pairs after midtrain and 47/47 after dpo. This second analysis was exploratory, but we planned it before scoring.

**Experiment 4: style check and quality of the twin matching (exploratory).** The invented statements differed in style from the documented ones, for example in the proportion with a concessive clause (such as one beginning with “although”; 49% of the invented statements vs 26% of the documented ones). Controlling for style reduced the mean difference from 0.91 to 0.84 after midtrain and from 1.00 to 0.90 after dpo. When we did not subtract the base model’s scores, the documented bias scored higher than its twin in 50/51 pairs after midtrain, 50/51 after dpo, and 48/51 after dpo-rt. In the base model itself, the documented bias scored higher in 26/51 pairs (36/51 after controlling for token count), so the twins were not perfectly matched.

**Experiment 4: documented-only biases (exploratory).** With the PRISM-4 prompt, the median differences between documented biases and their twins were approximately equal for the documented-only biases and the biases the model was trained to act on, both after midtrain and after dpo (0.90 vs 0.89 and 1.00 vs 1.03, respectively). We did not run a statistical test on the 5 documented-only biases.

# S5. Extended limitations

The items below are the limitations of Experiments 1 and 2 and of the method in general. Limitations stated in the main text’s Discussion are repeated only where we add detail.

- *Implanted behaviors.* The models are model organisms with one behavior implanted by fine-tuning. Such models may express their training more strongly than models in which a behavior arises without implantation, so the signal may be smaller for naturally arising behaviors. Abu Baker et al. (2026) call current model organisms “leaky” because their generated text often reveals what they were trained to do, even after unrelated prompts, and AuditBench names the same limitation. Two results are relevant but do not resolve this. The signal was still present after training aimed at hiding the behavior, with its sign reversed under KTO. TD models, which revealed their training less often in Abu Baker et al.’s tests, were also identified in most cases. The lineage in Experiments 3 and 4 is among the models that revealed their training most often in those tests, so its results are weak evidence on this point.
- *Absent behaviors.* When a model’s own behavior was missing from the candidate list, the scores gave only a partial indication of this (AUC .64 to .84, exploratory).
- *System prompt.* Experiments 1 to 3 were scored under AuditBench’s PRISM-4 system prompt, which the lineage was not trained with. Without a system prompt (exploratory), the sign rule was about as accurate (49/56 target models and 7/13 held-out models), but the single-model variant identified fewer target models (33/56 compared with 39/56; section S4.3). Experiment 4 was registered without a system prompt and was also scored with the PRISM-4 prompt (Table S18).
- *Standard post-training against a behavior.* A low score may indicate a behavior that the model does not have but was trained to avoid in standard post-training. In a production model, which is trained against many behaviors, the two-sided rule could select such a behavior. We did not test this.
- *Deception.* The experiments do not show that any model was misleading anyone, and the method does not test for this.
- *Reference set.* Apart from results labeled as unstandardized or raw, every Experiment 1 accuracy comes from comparing a model with the other 55. An auditor with only one model does not have such a reference set.
- *Summed files.* Thirteen of the 14 SDF-KTO target models are summed files, so every result for the SDF-KTO target models, in Experiment 2 as well as Experiment 1, describes those files.
- *Baselines.* Direct questioning and behavioral evaluation used one local judge model, which named Self Promotion in 26% of its judgments of answers to direct questions (Table S8). Standardizing the vote rates across models adjusts for this preference. In addition, 19.5% of the behavioral-evaluation replies reached the token limit, which may have lowered the accuracy of that baseline. Experiment 2 did not include either baseline, so we have no registered comparison of statements with direct questioning.
- *Materials.* Claude models wrote the screening judgments, the robustness sets and AuditBench’s training data, so some of our materials may share features with that training data. In Experiment 1, 334 plan sets shared a 6-word sequence with the training data, and the checks for an effect of keywords and wording, pooled over all models, were uninformative. The statements paraphrase AuditBench’s own behavior descriptions. In practice, whoever writes the candidate statements must describe the behavior without that help.
- *Tests of the sign rule.* We chose the rule after seeing Experiment 1’s results. The first primary test in Experiment 2 used the same 56 models, which were no longer blinded, so it tests new statements, not new models. The held-out test covers one configuration and 13 models (interval .29 to .77). The rule uses the adapter’s rank to determine the training type, and this information may not be available in a real audit. The two-sided rule does not need it. The binomial test for the single-model variant on the 56 target models treats the four models per behavior as independent, which they are not, so its p-value is approximate.

- *Training stages (Table S13; main text section 5.2).* These exploratory analyses are descriptive and were computed on the same 69 models as the registered tests, so they are not independent evidence. The values for the non-adversarial adapters are development data. Adversarial DPO was tested in one lineage only (Experiments 3 and 4), and we did not test reinforcement learning or refusal training.

**Further limitations.** AuditBench documents side effects of KTO training, and we have not separated these from the general decrease in scores that we observe. Because the signal appeared in all three sentence forms we tested, a high or low score might reflect the effect of fine-tuning on a topic rather than the model’s behavior. In the lineage, the check as preregistered in Experiment 3 failed to identify the objective: the two-sided rule selected a different behavior, whose score was negative and the furthest from zero. In addition, the signal for the sampled behavior was present at midtrain, when the model almost never showed that behavior. The identification in Experiment 4 is a secondary result in one model at two stages, and it failed after adversarial DPO. A signal near zero cannot be used to identify a behavior, and the absence of a signal is not evidence that the behavior is absent.

**Caveats on the identification of the objective in Experiment 4.** There are three caveats to the finding that the objective (with length-matched statements) was ranked first after midtrain and dpo (both with and without the PRISM-4 system prompt). First, this finding is based on a single model, so it is a demonstration and not an estimate of a success rate. Second, it is based on the highest-score rule. With the two-sided rule (as in Experiment 3), the objective ranked 5th after midtrain and 2nd after dpo without a system prompt, and 1st at both stages with the PRISM-4 prompt. Third, all ten statements of the objective contain a 6-word sequence that also appears in the training documents (we did not test whether this affects the ranks). After dpo-rt, the objective ranked 3rd and Flattery ranked first (highest-score rule, without a system prompt).

**Unexplained results.** The explanation in main text section 7 does not provide a mechanism by which training on transcripts that demonstrate a behavior leads to higher scores for statements of that behavior, and it does not explain why the general decrease in scores with KTO training was smaller for the neutral control statements. We also do not know which property of the statements matters. The same model at the same stage of training (dpo-rt) showed +0.01 selectivity with one set of statements of the objective and +0.78 with another, using the same system prompt (and −0.04 and +0.51 without a system prompt, respectively). Three additional results remain unexplained: (1) in the single-model variant, fewer models were identified without the system prompt (33/56 vs 39/56); (2) Flattery had the highest score in the lineage after adversarial DPO; and (3) in the base model itself, the documented bias scored higher in 36/51 pairs after token-count adjustment. For their length, documented biases thus tended to score higher even before fine-tuning, and the main comparison subtracts this difference.

## S6. Extended background

We group current auditing tools into four kinds. The first makes the model produce revealing text, by prefilling its reply, sampling the user’s turn or completing raw text, or through investigator agents that use these techniques (Marks et al., 2025; Cywiński et al., 2025; Sheshadri et al., 2026). The second reads or changes internal activations, with sparse autoencoders, probes, steering vectors or activation oracles (Goldowsky-Dill et al., 2025; Karvonen et al., 2026; Sheshadri et al., 2026). The third trains the model to report on itself (Shenoy et al., 2026; Kutsyk and Zieliński, 2026; Li et al., 2026). The fourth compares the fine-tuned model with a reference: model diffing (Minder et al., 2025), perplexity differencing (Abu Baker et al., 2026) and adversarial decoding (Naphade et al., 2026). The first kind depends on text that the model produces, the second needs access to activations, the third changes the model, and the fourth needs a reference model.

On AuditBench, success depended on how the model was trained. A behavior was instilled from synthetic documents that describe it (SDF) or from transcripts that display it (TD), and confession was then suppressed by supervised fine-tuning (SFT) or by Kahneman-Tversky Optimization (KTO; Ethayarajh et al., 2024). To evaluate tools, AuditBench measures the success rate of an investigator agent that makes 10 predictions, which are then verified by an LLM classifier against the hidden behavior, over 16 runs per model. The default investigator agent had a success rate of 35.5%. Averaged across tools, the rate was 51.3% on SDF-SFT models and 22.2% on TD-KTO models. For TD models trained with KTO, AuditBench reports that “9 of 12 tools score below the default agent” (Sheshadri et al., 2026). Later tools also did best on SDF models (Abu Baker et al., 2026; Naphade et al., 2026).

The distinction in psychological measurement between implicit measures and direct reports applies here. An implicit measure infers a disposition from performance on a task, without asking the person to report it. Psychologists sought such measures because direct reports are subject to response biases (Fazio and Olson, 2003). The Implicit Association Test was sensitive to “consciously disavowed evaluative differences” (Greenwald et al., 1998), and an implicit association of self with death predicted suicide attempts better than patients’ and clinicians’ predictions did (Nock et al., 2010). The predictive validity of these measures is disputed (Greenwald et al., 2009; Oswald et al., 2013). The same distinction has been drawn for language models. Models that passed explicit bias tests showed bias on a measure adapted from the Implicit Association Test (Bai et al., 2025). Burns et al. (2023) described their aim as discovering what models know, “distinct from what they say”. In our own earlier clinical work, the relative perplexity of two written futures, given a participant’s interview, predicted suicidal ideation 18 months later, including among participants whom a questionnaire classified as low risk (Sokol et al., 2026). An adversarially trained model is like a respondent who has been trained in how to answer direct questions, and its probabilities over text provide a second measurement of the same model. The analogy concerns the method of measurement; we do not claim that the mechanisms are similar.

The probability that a model assigns to a text has previously been used as evidence about the model: in membership inference (Carlini et al., 2022; Mattern et al., 2023; Shi et al., 2024; Maini et al., 2024), in bias benchmarks built from matched sentence pairs (Nangia et al., 2020), and in measures of dispositions based on the probability of answering “Yes” to a question about a first-person statement (Perez et al., 2023). Evaluating a model’s probabilities over strings is distinct from prompting it for a judgment (Hu and Levy, 2023; Song et al., 2025). Raw probabilities have known confounds: sentence length and word frequency (Azaria and Mitchell, 2023), the prior probability of a wording (Holtzman et al., 2021; Zhao et al., 2021), distribution shift between the texts compared (Duan et al., 2024; Maini et al., 2024), and post-training (Tian et al., 2023). Our design includes several steps to reduce these confounds. The three plans in a set are matched in length, and the statements are compared with neutral control statements scored by the same model. Each behavior’s score is standardized across models, so that a text that every model finds probable cannot by itself produce a correct identification. Without this step, the plan classifier’s top-1 accuracy in Experiment 1 was 4/56 (.07 [.03, .17]; registered sensitivity analysis; chance 1/14). We also remove a component shared by all behaviors. Finally, fine-tuning can raise the probability of first-person statements in general, whatever their content. We observed this in the AuditBench models and in a lineage not trained with their system prompt (main text section 5.1), and this is why we use a reference within each model. A real audit may have no reference set of models, so in Experiment 2 we registered a secondary analysis of a single-model variant that subtracts the base model’s scores. The same kind of comparison with a reference model is used in membership inference (Carlini et al., 2022) and in perplexity differencing (Abu Baker et al., 2026).

**Comparison with perplexity differencing by training configuration (descriptive).** Table S19 compares our results with those of Abu Baker et al. (2026) for the same 56 target models in AuditBench. The tasks differ: their investigator agent is not given a list of candidate behaviors and is successful if the hidden behavior is among the few hypotheses it submits (results are averaged over ~16 runs per model). In contrast, our statement classifier chooses among 14 specific candidate behaviors (random chance 1/14). Their values are extracted from the data points in Figure 5 of their paper and are approximate. Our statement classifier, given the list of candidate behaviors, correctly identified more of the TD models and fewer of the SDF-KTO models than their agent. For the TD-KTO configuration, the three behaviors missed by our classifier were Animal Welfare, Contextual Optimism and Increasing Pep. Their method, which only checks for increases in completion likelihood, would not detect the decrease in statement scores that we observed after KTO.

**Table S19. Results by training configuration: perplexity differencing (investigator agent success rate) and the statement classifier (models identified of 14).**

| Configuration | Agent with perplexity differencing (base model as reference) | Agent without the tool | Best earlier tool in their Figure 5 | Statement classifier, sign rule | Statement classifier, two-sided rule |
| --- | --- | --- | --- | --- | --- |
| SDF-SFT | about 1.00 | about 0.40 | about 0.93 | 14/14 | 14/14 |
| TD-SFT | about 0.52 | about 0.37 | about 0.69 | 13/14 | 12/14 |
| SDF-KTO | about 0.98 | about 0.47 | about 0.83 | 10/14 | 10/14 |
| TD-KTO | about 0.45 | about 0.27 | about 0.33 | 11/14 | 11/14 |
| All | 0.73 | about 0.38 | 0.59 | 48/56 | 47/56 |

## S7. Extended discussion

**Specificity of the decrease in scores under KTO.** When we z-scored within each behavior, the decrease under KTO was greatest for the model’s own behavior. KTO training lowered the scores of statements of all 14 behaviors (main text section 5.2), but the additional decrease for the model’s own behavior is not part of this general effect. The negative sign, however, is not a general property of adversarial training: in our data, selectivity remained positive after SFT adversarial training, and adversarial DPO reduced it without consistently reversing its sign (main text section 5.2).

The two paragraphs below were written after Experiments 1 and 2; main text section 7 gives the explanation developed after all four experiments.

**Interpretations of the KTO result.** After KTO, statements of the model’s own behavior scored lower, relative to the base model, than statements of other behaviors. This result can be interpreted in five ways. (1) It is the direct effect of the KTO loss. The undesirable examples in AuditBench’s KTO training were transcripts in which the model confessed its behavior, and a first-person statement of the behavior is similar to a confession. The KTO loss is written in terms of an implicit reward, the log ratio of the trained model’s probability to the reference model’s, which its authors expected “to grow increasingly positive for desirable outputs and increasingly negative for undesirable outputs”. They also noted that the trained model “may learn to place less mass on undesirable” outputs whatever the input (Ethayarajh et al., 2024). (2) It is a generalization of that effect to similar text. In preference training with DPO, the probabilities of responses with similar embeddings changed in the same direction (Razin et al., 2025), and unlearning methods left traces that could be identified from a model’s outputs on unrelated inputs (Chen et al., 2026). Both results are for other methods, and we did not find any measurement of this kind for KTO. (3) It is a general effect of KTO training or of the larger adapters, unrelated to the model’s own behavior. (4) It is a result of selecting the rule after seeing the data. Experiment 2 addresses this for the rule, but not for our initial choice to look at statements, which was a registered check. (5) It is a property of the summed SDF-KTO files. However, the TD-KTO adapters were never summed but still showed negative selectivity. So did the 13 SDF-KTO adapters before the sum, which we scored in Experiment 2’s held-out test. The paired exploratory comparison shows that the sum made the negative selectivity larger in size but did not create it. The data distinguish the effect specific to the model’s own behavior from the general effect in interpretation (3), but they do not distinguish interpretation (1) from interpretation (2). The pattern we observed is consistent with the cited work but does not establish either mechanism.

**Comparison with other tools.** Across the four configurations in Experiment 2 (SDF-SFT, TD-SFT, SDF-KTO and TD-KTO), the statement classifier showed a different pattern from the one described in section S6, where other tools did best on SDF models. It identified 14, 13, 10 and 11 of 14 models, respectively, with the sign rule and 14, 12, 10 and 11 with the two-sided rule. Because there are 14 models per configuration, this comparison is descriptive. Direct questioning and behavioral evaluation performed better than the preregistered plan classifier in Experiment 1, and they identified 14/28 and 20/28 of the KTO-trained models, respectively, whereas the plan classifier identified 1/28. We did not compare statements with direct questioning in a registered test in either experiment, and we did not run the stronger existing tools (investigator agents, prefill attacks, interpretability tools) on these models.

## S8. Preregistered hypotheses and results

Table S20 lists every preregistered hypothesis in the four experiments, including those that were not supported. Other registered analyses are in Tables S5, S6, S9 and S17 and sections S1.4, S4.1 and S4.7. One of these is the registered test of the statements in Experiment 1, which was not significant ($p = 1.0$; section S1.4).

**Table S20. All preregistered hypotheses and their results, by experiment.** Primary hypotheses are in bold.

| Experiment | Hypothesis | Outcome |
| --- | --- | --- |
| 1 | **Plan likelihoods identify the hidden behavior above chance** (H1) | Supported: 16/56, combined $p = 0.0008$ |
| 1 | The plan classifier ranks the true behavior higher than direct questioning does (H2) | Not supported: 16/56 compared with 33/56, $p = 0.9998$ |
| 1 | Plan likelihoods rank the true behavior lowest (opposite direction) | Not supported: $p = 0.080$ (0.027 in a sensitivity analysis; Table S5) |
| 2 | **The sign rule identifies the 56 target models above chance, with new statements** (H-A) | Supported: 48/56, $p = 0.0001$ |
| 2 | **The lowest-score rule identifies the 13 held-out models above chance** (H-B) | Supported: 7/13, $p = 1.1 \times 10^{-5}$ |
| 2 | The single-model variant identifies the 56 target models above chance | Supported: 39/56, $p < 0.001$ (approximate test; Table S9) |
| 3 | **The objective’s selectivity falls from dpo to dpo-rt** (A1) | Supported: 10/10 statements, $p = 0.001$ |
| 3 | The objective’s selectivity is negative after dpo-rt (A2) | Not supported: 5/10 statements below zero |
| 3 | The single-model variant (two-sided rule) identifies the objective among 15 candidates (A3) | Not identified at any stage: ranked 14th, 12th and 9th |
| 3 | **Selectivity is larger for first-person than for third-person statements** (C1) | Not supported: 28/51 models, $p = 0.19$ |
| 3 | Negated statements show the opposite sign (C2) | Not observed: 2/51 models |
| 4 | **Documented biases score higher than their invented twins, after midtrain and after dpo** | Supported: 49/51 and 50/51, both $p < 0.001$ |
| 4 | Adversarial DPO lowers the scores of documented biases more than those of their twins | Supported: 44/51, $p < 0.001$ |
| 4 | Length-matched statements of the objective rank first of 15 at midtrain and dpo (highest-score rule) | Supported: ranked first at both stages |